\documentclass[10pt,twocolumn,letterpaper]{article}

\usepackage[pagenumbers]{cvpr}

\input{preamble}

\definecolor{cvprblue}{rgb}{0.21,0.49,0.74}
\usepackage[pagebackref,breaklinks,colorlinks,allcolors=cvprblue]{hyperref}
\hypersetup{pdftitle={DuAG: Dual-Path Hopfield Attention Guidance for Flow-Based Vision-Language-Action Policies},pdfauthor={Kwanjoon Park, Kwanyoung Kim}}

\def\confName{CVPR}
\def\confYear{2027}

\title{\rev{DuAG: Dual-Path Hopfield Attention Guidance for Flow-Based Vision-Language-Action Policies}}

\author{Kwanjoon Park \qquad Kwanyoung Kim$^{\dagger}$\\
Department of AI, Gwangju Institute of Science and Technology (GIST)}

\begin{document}
\twocolumn[{%
\renewcommand\twocolumn[1][]{#1}%
\maketitle
\vspace{-1.2em}
\begin{center}
    \centering
    \includegraphics[width=0.89\textwidth]{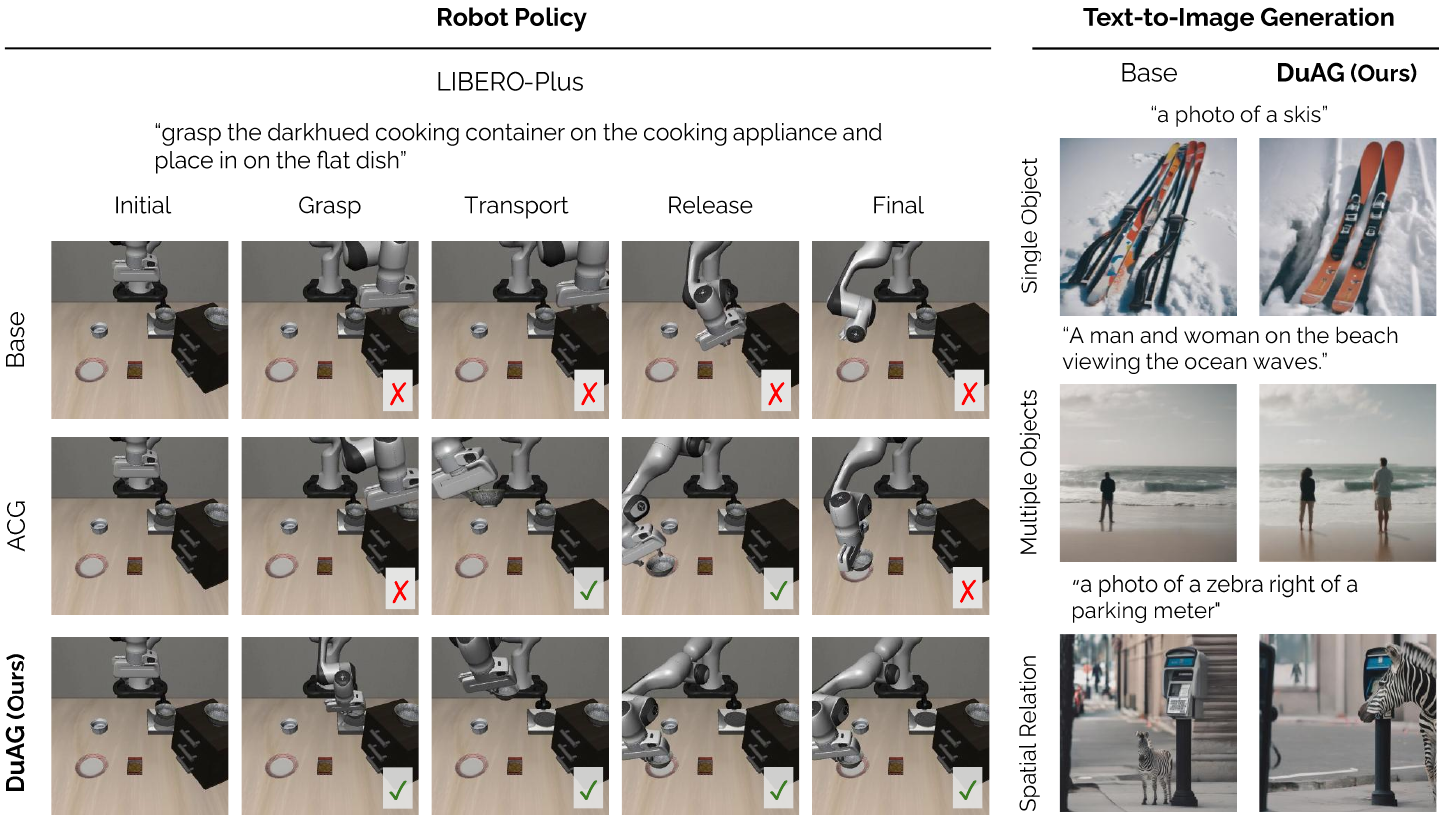}
    \vspace{-0.4em}
    \captionof{figure}{\rev{\textbf{\ours{} improves VLA policies without additional policy evaluations and extends to text-to-image generation.} (Left) LIBERO-Plus rollouts of the base policy, ACG~\cite{acg2025}, and \ours{} (Ours) on the same episode with a perturbed instruction (Language axis). (Right) SDXL samples without and with \ours{}.}}
    \label{fig:teaser}
\end{center}%
\vspace{-0.8em}
}]
{\renewcommand{\thefootnote}{\fnsymbol{footnote}}\footnotetext[2]{Corresponding author: \texttt{k0.kim@gist.ac.kr}}}

\begin{abstract}
\rev{Flow-based Vision-Language-Action (VLA) policies generate actions with flow matching, yet their vanilla sampling remains sensitive to variations in instructions, robot states, and observations, often yielding suboptimal actions. Image generators faced the same limitation, which inference-time guidance has addressed, and recent guidance for VLA policies brings this remedy at the cost of additional policy evaluations. In image generation, attention-space guidance avoids this cost by regulating attention as modern Hopfield retrieval, either sparsifying text cross-attention or rebalancing the symmetric and skew-symmetric components of self-attention. However, each method regulates a single attention type, and whether such guidance benefits robot policies remains elusive. Interestingly, we find that VLA policies depart from the image-generation picture: text retrieval benefits from sharpening rather than sparsification, and the asymmetry of self-attention shifts around grasp and release events. Based on these findings, we propose \ours{}, a training-free dual-path attention guidance grounded in modern Hopfield retrieval, which sharpens text retrieval in cross-attention and adapts asymmetric interactions in self-attention within a single policy evaluation. In extensive simulations on LIBERO-Plus and SimplerEnv, \ours{} consistently improves the success of GR00T N1.7 across language, robot-state, and visual perturbations, and also improves MolmoAct2 on LIBERO-Plus and MolmoSpaces. \ours{} further extends to text-to-image generation on SDXL, suggesting that the guidance generalizes across domains.}
\end{abstract}
   
\section{Introduction}
\label{sec:introduction}

\rev{Flow-based Vision-Language-Action (VLA) models~\cite{pi02024,gr00t2025,pi052025,smolvla2025,molmoact22026} extend diffusion-based visuomotor policies~\cite{diffusionpolicy2023} to flow-based action generation, producing motor commands conditioned on visual observations, language instructions, and robot states. While these models have shown promising manipulation capabilities, their vanilla sampling without external guidance remains sensitive to variations in initial robot configurations, sensory observations, and task instructions~\cite{liberoplus2026}, often yielding suboptimal actions~\cite{acg2025}.}

\rev{Image and video generators~\cite{ddpm2020,flowmatching2023} faced a similar limitation, since their standard sampling procedures often produce suboptimal results without guidance~\cite{cfg2022,dit2023}. Inference-time guidance, such as Classifier-Free Guidance (CFG)~\cite{cfg2022} and Perturbed Attention Guidance (PAG)~\cite{pag2024} with its video counterpart~\cite{stg2025}, has addressed it by steering the sampling trajectory toward more desirable outputs, at the cost of additional neural function evaluations (NFEs). Given the shared diffusion- and flow-based sampling, the same remedy has carried over to VLA policies. Action Coherence Guidance (ACG)~\cite{acg2025} is the robot counterpart of PAG, guiding away from a policy whose self-attention is perturbed, but requires an additional forward pass of the action expert at every sampling step.}

\rev{Since such guidance doubles the model evaluations, recent work in image generation has moved guidance into the attention space. Interpreting attention~\cite{hopfield2021} as modern Hopfield retrieval~\cite{krotov2016dense}, Kim~\etal~\cite{pladis2025} extrapolate text cross-attention toward sparse retrieval, a method called PLADIS, whereas Cho~\etal~\cite{cho2026} decompose self-attention into symmetric and skew-symmetric components and balance energy-based stability against circulation-driven interactions. These methods improve generation through the internal computations of the pretrained model, without additional full-model evaluations.}

\rev{However, each method regulates only one attention type, and no Hopfield interpretation of attention has been given for VLA policies at all. This raises a natural question:} \textit{Can attention-level guidance provide an efficient alternative for improving pretrained VLA policies?}

\begin{figure*}[t]
    \centering
    \includegraphics[width=0.95\textwidth]{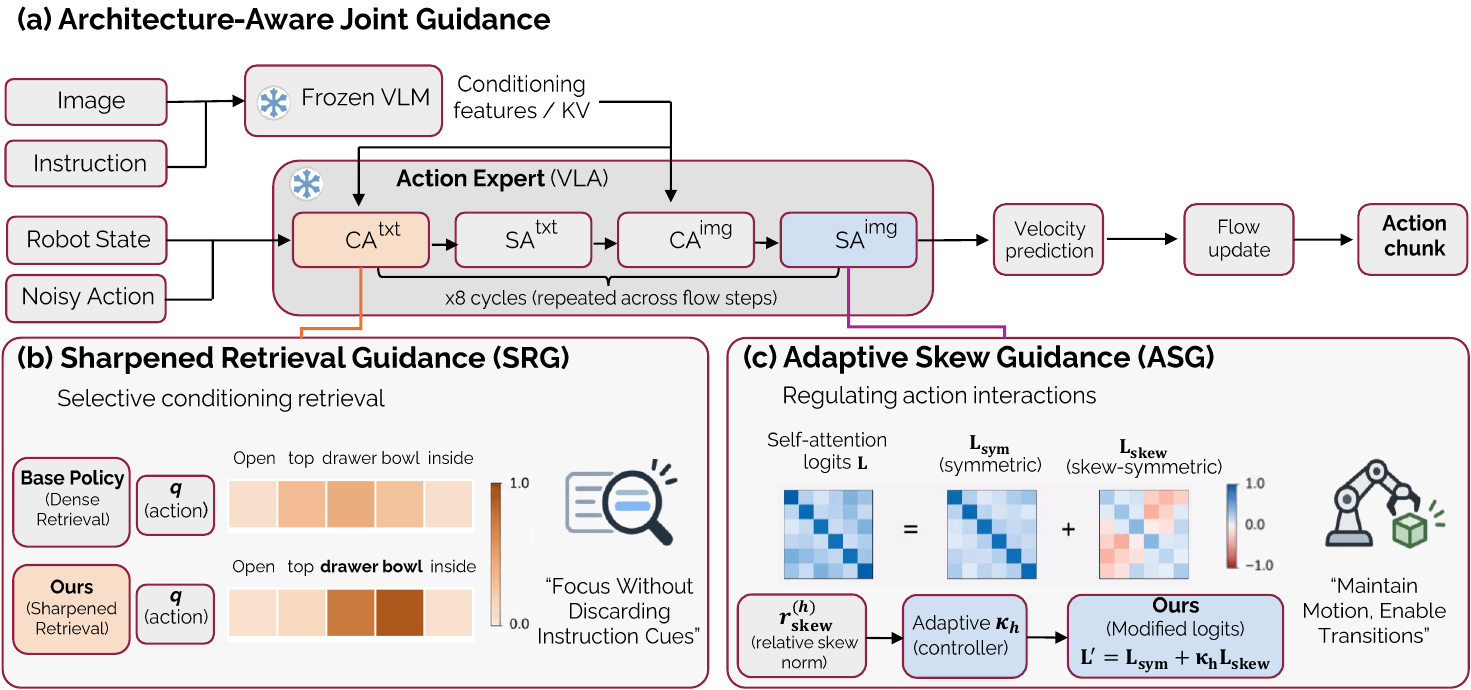}
    \caption{\rev{\textbf{Overview of \ours{}.} \ours{} is a training-free guidance that corrects both attention paths of the frozen action expert within a single policy evaluation. (a) Architecture-aware placement: Sharpened Retrieval Guidance (SRG) at every text cross-attention block and Adaptive Skew Guidance (ASG) at the post-image self-attention blocks. (b) SRG sharpens state- and action-to-text retrieval while keeping every text token in the support. (c) ASG attenuates the skew-symmetric interaction of each head according to its current share of the logits.}}
    \label{fig:method_overview}
\end{figure*}

\rev{To answer this question, we first analyze the cross-attention and self-attention of a flow-based VLA policy through modern Hopfield retrieval, and find that both behave differently from the picture drawn in image generation. In cross-attention, sparse retrieval improves text alignment in image generation by setting low-ranked text weights exactly to zero~\cite{pladis2025}. In VLA policies, this exact sparsification can discard instruction cues that later actions rely on (Fig.~\ref{fig:ca_retrieval_analysis}(a)), and sharpening text retrieval while keeping every token in the support outperforms it (Tab.~\ref{tab:exp_ablation}(c)). In self-attention, image generation strengthens the skew-symmetric circulation to escape metastable mixtures of patterns~\cite{cho2026}. In VLA policies, we find the opposite: the symmetric attractors carry the action, so the circulation should be attenuated rather than strengthened, yet not removed, since its share rises before grasping and releasing in successful episodes (Fig.~\ref{fig:sa_analysis}).}

\rev{Based on these findings, we propose \ours{}, a training-free dual-path attention guidance grounded in modern Hopfield retrieval. In cross-attention, \ours{} sharpens state-to-text and action-to-text retrieval without enforcing exact sparsity. In self-attention, it attenuates asymmetric action-token interactions according to their current share of the interaction logits. Combining the two is not trivial, since applying both to every block lowers Robot-axis success below either correction alone (Tab.~\ref{tab:exp_ablation}). We therefore apply the self-attention correction only after image cross-attention, all within the original policy evaluation.}

\rev{Our contributions are summarized as follows:}

\begin{itemize}
    \item We analyze the attention of flow-based VLA policies as modern Hopfield retrieval, showing that text retrieval benefits from sharpening and that the skew-symmetric circulation should be attenuated but retained.
    \item Building on this, we propose \ours{}, a training-free dual-path attention guidance that applies both corrections with architecture-aware placement in one policy evaluation.
    \item We demonstrate that \ours{} improves GR00T N1.7 on LIBERO-Plus~\cite{libero2023,liberoplus2026} and SimplerEnv~\cite{simplerenv2024}, generalizes to MolmoAct2, and extends to text-to-image generation on SDXL~\cite{sdxl2024}.
\end{itemize}

\section{Background}
\label{sec:background}

\subsection{\rev{Diffusion and Flow-Based Generative Models}}
\rev{Diffusion and flow-based generative models~\cite{ddpm2020,flowmatching2023,rectifiedflow2023} transport noise $\boldsymbol{z}_1\sim p_1=\mathcal{N}(\mathbf{0},\mathbf{I})$ to data $\boldsymbol{z}_0\sim p_0$ by integrating the ODE $d\boldsymbol{z}_t=\boldsymbol{v}_t(\boldsymbol{z}_t)\,dt$ backward from $t=1$ to $t=0$. Conditional flow matching~\cite{flowmatching2023,rectifiedflow2023} trains a velocity field $\boldsymbol{v}_\theta(\boldsymbol{z}_t,t,\boldsymbol{c})$ to regress the conditional velocity $\boldsymbol{z}_1-\boldsymbol{z}_0$ along the linear interpolant $\boldsymbol{z}_t=(1-t)\boldsymbol{z}_0+t\boldsymbol{z}_1$, minimizing $\mathbb{E}_{t,\boldsymbol{z}_0,\boldsymbol{z}_1}\|\boldsymbol{z}_1-\boldsymbol{z}_0-\boldsymbol{v}_\theta(\boldsymbol{z}_t,t,\boldsymbol{c})\|^2$ with $t\sim\mathcal{U}[0,1]$,}
\rev{where $\boldsymbol{c}$ denotes the conditions of the generator, such as a text prompt for an image or the instruction, camera images, and robot state for a policy, and we omit it below for brevity.} \rev{By Tweedie's formula}~\rev{\cite{efron2011tweedie,noise2score2021}}\rev{, the trained field gives the posterior mean of the clean sample}\rev{,}
\begin{equation}
\rev{\hat{\boldsymbol{z}}_0=\mathbb{E}[\boldsymbol{z}_0|\boldsymbol{z}_t]=\boldsymbol{z}_t-t\,\boldsymbol{v}_\theta(\boldsymbol{z}_t,t).}
\label{eq:bg_tweedie}
\end{equation}
\rev{Inference-time guidance modifies $\boldsymbol{v}_\theta$, and hence} \rev{$\hat{\boldsymbol{z}}_0$}\rev{, at every sampling step.} The sample $\boldsymbol{z}_0$ is an image or its latent in image generation and an action chunk generated by an action expert in flow-based VLA policies~\cite{gr00t2025,pi052025,smolvla2025}.

\subsection{\rev{Attention as Modern Hopfield Retrieval}}
\rev{In both settings, $\boldsymbol{v}_\theta$ is a transformer whose layers exchange information between tokens through attention~\cite{vaswani2017attention}. For queries $\mathbf{Q}$, keys $\mathbf{K}$, and values $\mathbf{V}$, scaled dot-product attention computes}
\begin{equation}
\rev{\mathrm{At}(\mathbf{Q},\mathbf{K},\mathbf{V})=\softmax(\mathbf{L})\,\mathbf{V},\qquad
\mathbf{L}=\frac{\mathbf{Q}\mathbf{K}^{\top}}{\sqrt{d}},}
\label{eq:bg_attention}
\end{equation}
\rev{where $\mathbf{L}$ holds the pre-softmax logits. The action experts of flow-based VLA policies, \eg, GR00T~\cite{gr00tn172026,gr00t2025}, alternate two uses of it. In cross-attention, the queries come from the state and noisy-action tokens, and the keys and values from the language or image tokens of the vision-language backbone. In self-attention, all three come from the state and action tokens. Ramsauer~\etal~\cite{hopfield2021} show that this computation is one retrieval step of a modern Hopfield network.}

\noindent\rev{\textbf{Cross-attention as retrieval.} A query $\mathbf{x}$, a row of $\mathbf{Q}$, retrieves from $P$ stored patterns $\boldsymbol{\Xi}=[\boldsymbol{\xi}_1,\ldots,\boldsymbol{\xi}_P]\in\mathbb{R}^{d\times P}$, the corresponding keys, by descending the energy}
\begin{equation}
\rev{
\begin{aligned}
E_{\mathrm{Dense}}(\mathbf{x})
&=-\lse(\beta,\boldsymbol{\Xi}^{\top}\mathbf{x})+\tfrac{1}{2}\langle\mathbf{x},\mathbf{x}\rangle,\\
\mathcal{T}_{\mathrm{Dense}}(\mathbf{x})
&=\boldsymbol{\Xi}\,\softmax(\beta\boldsymbol{\Xi}^{\top}\mathbf{x}),
\end{aligned}}
\label{eq:bg_dense}
\end{equation}
\rev{where $\lse(\beta,\mathbf{z})=\beta^{-1}\log\sum_{\mu=1}^{P}\exp(\beta z_\mu)$} \rev{and $\beta$ is the inverse temperature. With $\beta=1/\sqrt{d}$, the update $\mathcal{T}_{\mathrm{Dense}}$ in Eq.~\eqref{eq:bg_dense} is equivalent to the attention of Eq.~\eqref{eq:bg_attention} up to the value projection~\cite{hopfield2021}.}

\rev{A pattern $\boldsymbol{\xi}_\mu$ is retrieved reliably when it is well separated, that is, when every query in} \rev{a sphere around it converges to it~\cite{hopfield2021,sparsehopfield2023}. This depends on its separation from the other patterns,}
\begin{equation}
\Delta_\mu=\min_{\nu\ne\mu}\big[\langle\boldsymbol{\xi}_\mu,\boldsymbol{\xi}_\mu\rangle-\langle\boldsymbol{\xi}_\mu,\boldsymbol{\xi}_\nu\rangle\big],
\label{eq:bg_separation}
\end{equation}
\rev{where $\Delta_\mu$ measures how much more $\boldsymbol{\xi}_\mu$ matches itself than its closest competitor $\boldsymbol{\xi}_\nu$, so a larger $\Delta_\mu$ makes $\boldsymbol{\xi}_\mu$ easier to retrieve. Hu~\etal~\cite{sparsehopfield2023} show that retrieval succeeds when $\Delta_\mu$ exceeds the required separation}
\begin{equation}
\rev{\Delta_\mu\geq\Delta^{\star}(\beta,\delta)=
\frac{1}{\beta}\ln\!\left(\frac{2(P-1)m}{R+\delta}\right)+2mR,}
\label{eq:bg_well_sep}
\end{equation}
\rev{where $m=\max_\mu\|\boldsymbol{\xi}_\mu\|$}\rev{, $R$ is the radius of the sphere, half the minimum distance between patterns,} \rev{and $\delta\ge0$ is the reduction in retrieval error of sparse over dense retrieval, with $\delta=0$ for dense retrieval~\cite{hopfield2021}.} \rev{Otherwise, retrieval stops near the mean of similar patterns, a metastable state that mixes them. The threshold has two levers, $\beta$ and $\delta$: a larger $\beta$ lowers it without changing the similarity order, whereas sparse retrieval raises $\delta$ by assigning exactly zero weight to low-similarity patterns with $\entmax$, $\alpha>1$~\cite{sparsehopfield2023,stanhop2024,entmax2019}. PLADIS~\cite{pladis2025} uses the $\delta$ lever for text cross-attention in image generation,}
\begin{equation}
\rev{\mathrm{At}'=\mathrm{At}+\lambda\,(\mathrm{At}_{\alpha}-\mathrm{At})},
\label{eq:bg_pladis}
\end{equation}
\rev{where $\mathrm{At}_{\alpha}$ replaces the softmax of Eq.~\eqref{eq:bg_attention} with} \rev{$\entmax$} \rev{and $\lambda>1$ is the guidance scale.}

\noindent\rev{\textbf{Self-attention as interaction.}} \rev{In self-attention, the logits $\mathbf{L}\in\mathbb{R}^{N\times N}$ of $N$ tokens form a square matrix of pairwise token associations, an associative memory~\cite{cho2026} that Cho~\etal~decompose as}
\begin{equation}
\rev{
\begin{aligned}
\mathbf{L}&=\mathbf{L}_{\sym}+\mathbf{L}_{\skw},\\
\mathbf{L}_{\sym}&=\tfrac{1}{2}(\mathbf{L}+\mathbf{L}^{\top}),\quad
\mathbf{L}_{\skw}=\tfrac{1}{2}(\mathbf{L}-\mathbf{L}^{\top}).
\end{aligned}}
\label{eq:bg_sym_skew}
\end{equation}
\rev{The symmetric part plays the role of the weight matrix of a classical Hopfield network~\cite{hopfield1982neural}. It defines an energy $E(\mathbf{s})=-\tfrac{1}{2}\mathbf{s}^{\top}\mathbf{L}_{\sym}\mathbf{s}$ over a token-level state $\mathbf{s}\in\mathbb{R}^{N}$, whose local minima are the attractors that the tokens settle into~\cite{cho2026}. Some minima mix several patterns rather than one, and these metastable mixtures appear as blended, incoherent structures in generated images.}

\rev{The skew-symmetric part leaves this energy unchanged, since $\mathbf{s}^{\top}\mathbf{L}_{\skw}\mathbf{s}=0$, and instead moves the state at a constant energy. This circulation can carry the state out of a mixture.} \rev{Cho~\etal~\cite{cho2026} therefore scale the circulation and blend the result with the original attention,}
\begin{equation}
\rev{
\begin{aligned}
\mathrm{At}_{\kappa}&=\softmax(\mathbf{L}_{\sym}+\kappa\mathbf{L}_{\skw})\,\mathbf{V},\\
\widetilde{\mathrm{At}}&=\mathrm{At}+\omega\,(\mathrm{At}_{\kappa}-\mathrm{At}),
\end{aligned}}
\label{eq:bg_cho}
\end{equation}
\rev{where $\kappa$ scales the circulation, with $\kappa=1$ recovering Eq.~\eqref{eq:bg_attention}, and $\omega>1$ extrapolates away from the original attention. Moderate circulation repairs incoherent structures and adds variation, trading fidelity for diversity, whereas excessive circulation destabilizes the retrieval.} \rev{For SDXL, they strengthen the circulation with $\kappa>1$.}

\section{Motivation}
\label{sec:motivation}

\begin{figure}[t]
  \centering
  \includegraphics[width=0.92\columnwidth]{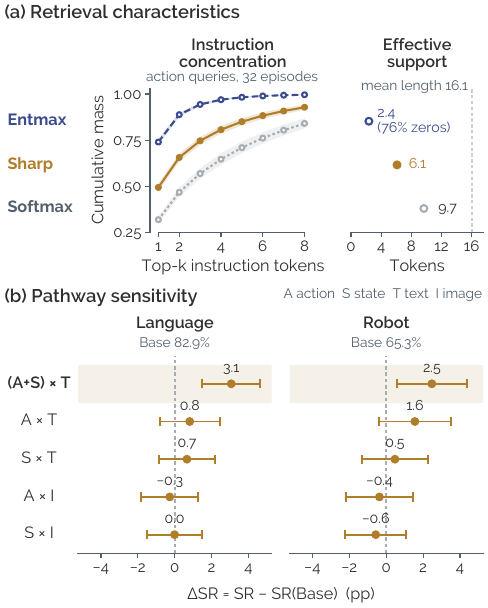}
  \vspace{-1.0em}
  \caption{\rev{\textbf{Cross-attention retrieval.} (a) Top-$k$ attention mass and effective support. (b) Success-rate change when sharpening each} \rev{(query, key)} \rev{pathway or both text pathways jointly ((A+S)$\times$T). Error bars: 95\% CIs. (b) setup in \cref{app:protocol_stats}.}}
  \label{fig:ca_retrieval_analysis}
  \vspace{-1em}
\end{figure}

\rev{In this section, we ask whether the Hopfield view behind attention guidance in image generation} \rev{holds for} \rev{a flow-based VLA policy.} \rev{On GR00T N1.7~\cite{gr00tn172026,gr00t2025} and LIBERO-Plus~\cite{liberoplus2026},} \rev{Sec.~\ref{sec:motivation_ca} examines cross-attention as retrieval from the instruction memory and Sec.~\ref{sec:motivation_sa} self-attention as interaction among state and action tokens.}

\subsection{\rev{Cross-Attention: Sharp but Dense Retrieval}}
\label{sec:motivation_ca}
\rev{Sparse retrieval improves text alignment in image generation~\cite{pladis2025}, but it discards every instruction token below its threshold, including cues that later actions may need. To test which property matters for action generation, we compare three retrieval distributions} \rev{in text cross-attention, where state and action queries $\mathbf{Q}$ read instruction keys $\mathbf{K}_{\txt}$ through $\mathbf{L}_{\txt}=\mathbf{Q}\mathbf{K}_{\txt}^{\top}/\sqrt{d}$,}
\begin{equation}
\rev{
\begin{aligned}
\mathbf{P}_{\mathrm{dense}}&=\softmax(\mathbf{L}_{\txt}),\quad
\mathbf{P}_{\mathrm{sharp}}=\softmax(\beta_s\mathbf{L}_{\txt}),\\
\mathbf{P}_{\mathrm{sparse}}&=\entmax(\mathbf{L}_{\txt}),
\end{aligned}}
\label{eq:motivation_retrieval}
\end{equation}
\rev{with} \rev{$\beta_s=2$ and $\alpha=1.5$.} \rev{All three preserve the similarity order of the instruction patterns. Sharpening raises the inverse temperature of Eq.~\eqref{eq:bg_dense} to $\beta_s/\sqrt{d}$, whereas sparsification also shrinks the support,} \rev{the set of instruction tokens with nonzero weight,} \rev{$\operatorname{supp}(\mathbf{P}_{\mathrm{sparse}})\subseteq\operatorname{supp}(\mathbf{P}_{\mathrm{sharp}})=\operatorname{supp}(\mathbf{P}_{\mathrm{dense}})$.} \rev{Both reduce the retrieval error through the two levers of Eq.~\eqref{eq:bg_well_sep}, sharpening through $\beta$ and sparsification through $\delta$.} \rev{The $\beta$ lever alone already guarantees a lower threshold without removing any pattern, as follows.}

\begin{lemma}[\rev{\cite{sparsehopfield2023}}]
\label{lem:sharp}
\rev{For $\beta_s>1$, sharpened retrieval keeps the support of dense retrieval and requires a smaller separation, $\Delta^{\star}(\beta_s\beta,0)<\Delta^{\star}(\beta,0)$.}
\end{lemma}
\rev{Sharpening can thus make instruction retrieval more selective while every instruction token remains retrievable, which Fig.~\ref{fig:ca_retrieval_analysis}(a) examines empirically.}

\noindent\rev{\textbf{Concentration and effective support.} In Fig.~\ref{fig:ca_retrieval_analysis}(a), sharpening places more mass on the leading instruction tokens than dense retrieval while keeping an effective support of 6.1 of 16.1 tokens, against 9.7 for dense retrieval. $\entmax$ concentrates further but keeps only 2.4 tokens and sets 76\% of the weights to zero, leaving little of the instruction to read. Manipulation often needs several cues at once: the object, its location, and the goal. Consistent with Lemma~\ref{lem:sharp}, sharpened retrieval reaches higher average success than sparse retrieval in most configurations (\cref{tab:app_entmax}).}

\noindent\rev{\textbf{Choice of sharpened pathway.} To find where sharpening helps, in Fig.~\ref{fig:ca_retrieval_analysis}(b) we sharpen each of the four (query, key) pathways, action or state queries with text or image keys, and the two text pathways jointly, on the Language and Robot axes. Sharpening either text pathway alone raises both axes slightly, whereas sharpening either image pathway brings no gain. Sharpening the text retrieval of action and state queries jointly gives clearly the largest gain on both axes (\cref{tab:app_pathway}), so the two queries complement each other. Every query should thus retrieve the instruction more selectively than the image, which defines SRG (Sec.~\ref{sec:method_ca}).}

\subsection{\rev{Self-Attention: Attenuated but Retained Skew}}
\label{sec:motivation_sa}
\rev{Unlike an image, an action chunk must stay temporally coherent~\cite{acg2025}: consecutive actions should be smooth and change the motion only when the task moves to its next phase. To examine what circulation does under this requirement, we decompose the logits of each self-attention head of the action expert as in Eq.~\eqref{eq:bg_sym_skew} and measure its relative skew norm}
\begin{equation}
\rev{r_{\skw}=\frac{\|\mathbf{L}_{\skw}\|_F^2}{\|\mathbf{L}\|_F^2},}
\label{eq:motivation_skew_ratio}
\end{equation}
\rev{the share of the logits carried by circulation, since the two parts are orthogonal and $\|\mathbf{L}\|_F^2=\|\mathbf{L}_{\sym}\|_F^2+\|\mathbf{L}_{\skw}\|_F^2$.}

\begin{figure}[t]
  \centering
  \includegraphics[width=\columnwidth,trim=0 8 0 0,clip]{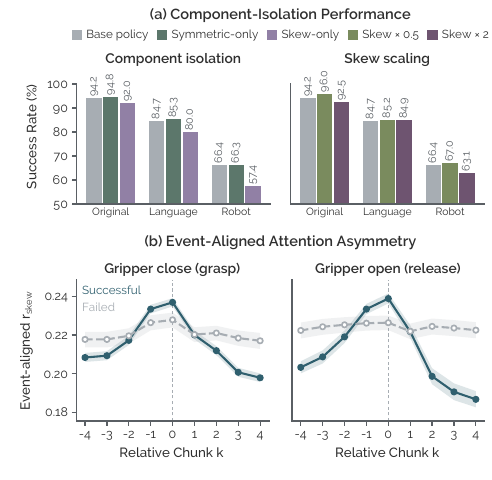}
  \vspace{-1.0em}
  \caption{\rev{\textbf{Self-attention components.} (a) Success with symmetric-only or skew-only self-attention, and with $\mathbf{L}_{\skw}$ scaled by a constant $\kappa\in\{0.5,2\}$. (b)} \rev{$r_{\skw}$ around gripper-close (grasp) and gripper-open (release) commands in successful and failed episodes, averaged over Language and Robot. $k$: chunk index relative to the command. Shading: 95\% CIs.}}
  \label{fig:sa_analysis}
  \vspace{-0.5em}
\end{figure}

\noindent\rev{\textbf{Role of each component.} To see which part the policy relies on, we keep only $\mathbf{L}_{\sym}$ or $\mathbf{L}_{\skw}$ as the logits of every self-attention layer (Fig.~\ref{fig:sa_analysis}(a)). Skew-only attention lowers success on every axis, most on Robot (9.0 pp), so circulation alone cannot hold the action on a motion mode. Symmetric-only attention, which removes the circulation, brings no clear gain and slightly lowers Robot success. Scaling $\mathbf{L}_{\skw}$ by a constant $\kappa$ (Eq.~\eqref{eq:bg_cho}) shows the direction to take: attenuating it with $\kappa=0.5$ improves every axis, whereas strengthening it with $\kappa=2$, in the direction used for SDXL, lowers Original and Robot success by 1.7 and 3.3 pp.} \rev{The circulation should therefore be attenuated rather than strengthened, but not removed. Since stronger circulation leaves fewer stable attractors~\cite{cho2026}, attenuating it keeps those that hold the action on a motion mode, whereas removal leaves no force to switch modes.}

\noindent\rev{\textbf{Circulation around motion transitions.} Let $k$ index the action chunks relative to a gripper-close (grasp) or gripper-open (release) command, with $k=0$ the chunk that issues it. In successful episodes, $r_{\skw}$ stays low, rises as the grasp and release commands approach, peaks at $k=0$, and declines afterward, whereas in failed episodes it stays above the successful level away from the commands and shows no distinct rise (Fig.~\ref{fig:sa_analysis}(b); \cref{app:event_alignment}). Successful episodes thus keep the circulation low while holding a motion mode and raise it only when leaving one mode for the next, whereas failed episodes keep it high throughout. The attenuation should therefore be stronger when $r_{\skw}$ is higher, lowering this persistent circulation while keeping the brief rise at the commands. We thus set it from the current $r_{\skw}$, not a constant $\kappa$, which defines ASG (Sec.~\ref{sec:method_sa}).}
\section{\rev{\ours{}: Dual-Path Attention Guidance}}
\label{sec:method}

\rev{Building upon the findings of Sec.~\ref{sec:motivation}, in this section we introduce \ours{}, a training-free dual-path attention guidance for flow-based VLA policies (Fig.~\ref{fig:method_overview}).} \rev{Like PLADIS in cross-attention and Cho~\etal~in self-attention (Eqs.~\eqref{eq:bg_pladis} and~\eqref{eq:bg_cho}), each path extrapolates the pretrained attention $\mathrm{At}$ toward a target attention,}
\begin{equation}
\rev{\widetilde{\mathrm{At}}=\mathrm{At}+s\,(\mathrm{At}^{\star}-\mathrm{At}),}
\label{eq:method_template}
\end{equation}
\rev{where $\widetilde{\mathrm{At}}$ is the guided output that replaces $\mathrm{At}$ in the block, $\mathrm{At}^{\star}$ changes one Hopfield parameter of the logits, and $s$ is the guidance scale:} \rev{Sharpened Retrieval Guidance (SRG)} \rev{changes} \rev{the inverse temperature of instruction retrieval (Sec.~\ref{sec:method_ca}), and Adaptive Skew Guidance (ASG)} \rev{modifies} \rev{the circulation scale of state and action interactions (Sec.~\ref{sec:method_sa}). Sec.~\ref{sec:method_joint} shows that the corrections are complementary and places them in one policy evaluation.}

\subsection{\rev{Sharpened Retrieval Guidance}}
\label{sec:method_ca}

\rev{Following Sec.~\ref{sec:motivation_ca}, SRG extrapolates text retrieval toward a sharper softmax distribution without imposing exact sparsity.} \rev{With the text logits $\mathbf{L}_{\txt}$ of Eq.~\eqref{eq:motivation_retrieval} and the text values $\mathbf{V}_{\txt}$, SRG replaces the sparse target of PLADIS (Eq.~\eqref{eq:bg_pladis}) with the sharpened one,}
\begin{equation}
\rev{
\begin{aligned}
\mathrm{At}_{\beta_s}&=\softmax(\beta_s\mathbf{L}_{\txt})\,\mathbf{V}_{\txt},\\
\mathrm{At}^{\mathrm{SRG}}&=\mathrm{At}+\lambda\,(\mathrm{At}_{\beta_s}-\mathrm{At}),
\end{aligned}}
\label{eq:method_ssc}
\end{equation}
\rev{where $\lambda\geq0$ is the guidance scale. By Lemma~\ref{lem:sharp}, SRG lowers the required separation through $\beta$ while keeping every instruction token in the support.} \rev{Guided by} \rev{Fig.~\ref{fig:ca_retrieval_analysis}(b), we apply SRG to state-to-text and action-to-text queries in every text cross-attention block.}

\begin{figure}[t]
  \centering
  \includegraphics[width=\columnwidth]{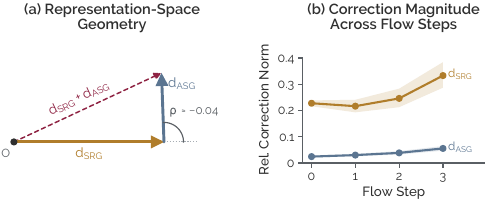}
  \vspace{-2.2em}
  \caption{\rev{\textbf{Corrections of SRG and ASG.} (a) Directions of $\mathbf{d}_{\mathrm{SRG}}$, $\mathbf{d}_{\mathrm{ASG}}$, and their sum. (b) Relative correction norms per flow step.}}
  \label{fig:joint_corrections}
  \vspace{-0.5em}
\end{figure}

\subsection{\rev{Adaptive Skew Guidance}}
\label{sec:method_sa}

\rev{Following Sec.~\ref{sec:motivation_sa}, ASG keeps the blending of} \rev{Cho~\etal} \rev{(Eq.~\eqref{eq:bg_cho}) but attenuates the circulation of each head by its current} \rev{relative skew norm.} \rev{For the self-attention logits $\mathbf{L}$ of the state and noisy-action tokens, with parts $\mathbf{L}_{\sym}$ and $\mathbf{L}_{\skw}$ (Eq.~\eqref{eq:bg_sym_skew}), ASG computes}
\begin{equation}
\rev{
\begin{aligned}
\kappa_h&=\max\big(1-\gamma\,r_{\skw}^{(h)},\,0\big),\\
\mathrm{At}_{\kappa_h}&=\softmax(\mathbf{L}_{\sym}+\kappa_h\mathbf{L}_{\skw})\,\mathbf{V},\\
\mathrm{At}^{\mathrm{ASG}}&=\mathrm{At}+\omega\,(\mathrm{At}_{\kappa_h}-\mathrm{At}),
\end{aligned}}
\label{eq:method_asc}
\end{equation}
\rev{where $\gamma\geq0$ sets the attenuation strength and $\omega=1$ recovers direct replacement of the logits.} \rev{The relative skew norm equals $(1-\eta)/2$ for the functional symmetry index $\eta=(\|\mathbf{L}_{\sym}\|_F^2-\|\mathbf{L}_{\skw}\|_F^2)/\|\mathbf{L}\|_F^2$ of Cho~\etal~\cite{cho2026}, so the quantity diagnosed in Sec.~\ref{sec:motivation_sa} becomes the control.} \rev{For each head $h$, ASG computes $r_{\skw}^{(h)}$ from the logits of that head and sets $\kappa_h$ by Eq.~\eqref{eq:method_asc}, since heads differ in how much of their logits the circulation carries. ASG changes only the circulation and leaves $\mathbf{L}_{\sym}$, and thus the attractors, unchanged. Since $0<\kappa_h\le1$ for $\gamma<1$, the circulation is reduced but never removed.}

\rev{Since every forward pass recomputes $r_{\skw}^{(h)}$ per layer and head, the attenuation follows the current state without event labels, unlike Fig.~\ref{fig:sa_analysis}(b): it lowers the circulation throughout, while its rise at motion transitions remains (\cref{app:proofs}).}

\subsection{\rev{Complementary Corrections and Placement}}
\label{sec:method_joint}

\rev{To check that SRG and ASG do not conflict on the action-token output they share, we compare the outputs $\mathbf{y}$, $\mathbf{y}^{\mathrm{SRG}}$, and $\mathbf{y}^{\text{\ours{}}}$ of the action expert under the base, SRG-only, and \ours{} configurations for an identical input $(\boldsymbol{z}_t,t,\boldsymbol{c})$,}
\begin{equation}
\rev{
\begin{aligned}
\mathbf{d}_{\mathrm{SRG}}&=\mathbf{y}^{\mathrm{SRG}}-\mathbf{y},\quad
\mathbf{d}_{\mathrm{ASG}}=\mathbf{y}^{\text{\ours{}}}-\mathbf{y}^{\mathrm{SRG}},\\
\rho&=\frac{\langle\mathbf{d}_{\mathrm{SRG}},\mathbf{d}_{\mathrm{ASG}}\rangle}{\|\mathbf{d}_{\mathrm{SRG}}\|\,\|\mathbf{d}_{\mathrm{ASG}}\|},
\end{aligned}}
\label{eq:method_corrections}
\end{equation}
\rev{where} \rev{$\mathbf{d}_{\mathrm{ASG}}$} \rev{is the change that ASG adds on top of SRG. In Fig.~\ref{fig:joint_corrections}(a), the two corrections are nearly orthogonal, with $\rho\approx-0.04$ on average. ASG thus adds a correction that SRG does not provide, rather than repeating or reversing the sharpened retrieval.}

\noindent\rev{\textbf{Architecture-aware placement.}} \rev{The action expert stacks eight groups of four blocks,}
\begin{equation}
\rev{\big[\,\applied{\overset{\mathrm{SRG}}{\mathrm{CA}^{\txt}}}\rightarrow\mathrm{SA}^{\txt}\rightarrow\mathrm{CA}^{\img}\rightarrow\applied{\overset{\mathrm{ASG}}{\mathrm{SA}^{\img}}}\,\big]\times8,}
\label{eq:method_architecture}
\end{equation}
\rev{where $\mathrm{CA}$ and $\mathrm{SA}$ denote cross- and self-attention, and $\mathrm{SA}^{\txt}$ and $\mathrm{SA}^{\img}$ the self-attention after the text and image cross-attention. \ours{} applies SRG to every $\mathrm{CA}^{\txt}$ and ASG to every $\mathrm{SA}^{\img}$ (Fig.~\ref{fig:method_overview}(a)),} \rev{the last block of each group, where state and action tokens interact after reading both the instruction and the image. The other two blocks retain their pretrained computation (Sec.~\ref{sec:exp_placement}). \cref{alg:duag} summarizes the procedure.}

\section{Experiments}
\label{sec:experiments}
\begin{table*}[t]
\centering
\caption{\textbf{LIBERO-Plus and SimplerEnv results on GR00T N1.7} (SR \%, $\uparrow$). Bold: best.}
\label{tab:exp_main}
\vspace{-0.5em}
\small
\setlength{\tabcolsep}{5pt}
\begin{tabular}{lcccccc}
\toprule
& \multicolumn{5}{c}{LIBERO-Plus} & SimplerEnv \\
\cmidrule(lr){2-6}\cmidrule(lr){7-7}
Method & Original & Language & Robot & Noise & Avg. & WidowX \\
\cmidrule(r){1-1}\cmidrule(lr){2-6}\cmidrule(lr){7-7}
Base policy (unguided) & 94.25 & 84.72 & 66.39 & 86.15 & 82.88 & 66.47 \\
\midrule
\multicolumn{7}{l}{\textit{Image generation methods}} \\
PLADIS~\cite{pladis2025} & 92.50 & 88.23 & \textbf{69.73} & 85.86 & 84.08 & 64.48 \\
\rev{Cho~\etal}~\cite{cho2026} & 94.75 & 84.51 & 65.81 & 86.28 & 82.84 & 62.90 \\
\rev{PLADIS + Cho~\etal} & 92.25 & 87.99 & 67.31 & 85.26 & 83.20 & 62.30 \\
\midrule
\multicolumn{7}{l}{\textit{Robot manipulation methods}} \\
ACG~\cite{acg2025} & 91.00 & 79.64 & 63.83 & 83.07 & 79.39 & 61.11 \\
\midrule
\rowcolor{oursrow}
\textbf{\rev{\ours{}} (Ours)} & \textbf{95.50} & \textbf{89.94} & 69.23 & \textbf{86.98} & \textbf{85.41} & \textbf{70.83} \\
\bottomrule
\end{tabular}
\end{table*}

\subsection{Experimental Setup}
\label{sec:exp_setup}
\rev{To validate that dual-path attention guidance makes flow-based VLA policies robust to perturbations, we conduct experiments on two policies and two benchmarks.}

\noindent\rev{\textbf{Models and benchmarks.} We apply \ours{} without additional training to GR00T N1.7~\cite{gr00tn172026,gr00t2025}, using its LIBERO~\cite{libero2023} checkpoints (training step 18,000, one per suite), and to MolmoAct2~\cite{molmoact22026}. Our main benchmark is LIBERO-Plus~\cite{liberoplus2026}, which perturbs the LIBERO-10, Goal, Object, and Spatial suites along seven dimensions. We evaluate its Original set and the Language, Robot, and Noise dimensions (\cref{app:models_datasets}), and GR00T N1.7 also on the WidowX setup of SimplerEnv~\cite{simplerenv2024}. MolmoAct2, which has no SimplerEnv checkpoint, is evaluated on LIBERO-Plus and on the Pick and \revnew{Open} tasks of MolmoSpaces~\cite{molmospaces2026}.}

\noindent\rev{\textbf{Evaluation protocol.} We keep the original four-step flow sampler, execute eight actions per chunk, and cap each episode at 720 environment steps. We report success rate (SR, \%), averaging the four suites equally within each LIBERO-Plus axis and the four axes equally for the average, with matched episodes and initial conditions.}

\noindent\rev{\textbf{Baselines and guidance settings.} We compare with two attention guidance methods from image generation, PLADIS~\cite{pladis2025} and Cho~\etal~\cite{cho2026}, and with ACG~\cite{acg2025} for robot policies. The guidance scales of each axis and of the baselines are given in \cref{app:implementation}.}

\subsection{Main Results}
\label{sec:exp_main}
\noindent\rev{\textbf{LIBERO-Plus and SimplerEnv.} To verify that dual-path guidance makes a flow-based policy robust to perturbations, we compare \ours{} with the guidance baselines in Tab.~\ref{tab:exp_main}. \ours{} achieves the highest average success on LIBERO-Plus and improves the base policy on all four axes. The largest gain appears on Language, where the actions must retrieve a perturbed instruction (Sec.~\ref{sec:motivation_ca}). Guidance designed for image generation transfers only partially: PLADIS lowers Original and Noise, and Cho~\etal~remain at the base level. ACG lowers every axis despite doubling the policy evaluations. On SimplerEnv WidowX, \ours{} also improves the base policy (per task in \cref{tab:app_simplerenv}). Attention guidance thus helps a VLA policy when it follows the diagnoses of Sec.~\ref{sec:motivation} rather than image-generation settings.}

\noindent\rev{\textbf{Generalization to other policies.} To test whether the gains depend on the GR00T architecture, we apply \ours{} to MolmoAct2 (Tab.~\ref{tab:exp_cross_model}), applying SRG to the instruction keys of every cross-attention and ASG to every other self-attention of its 36 blocks (\cref{app:other_bench_protocol}). \ours{} improves MolmoAct2 on both LIBERO-Plus and MolmoSpaces, indicating that the two diagnoses hold beyond GR00T for flow-based policies whose action expert separates cross- and self-attention.}
\noindent\rev{\textbf{Qualitative results.} Fig.~\ref{fig:teaser} (left) compares the base policy, ACG, and \ours{} on the same episode from the Language axis of LIBERO-Plus. The base policy and ACG both reach for the wrong object, and although ACG transports and places it, the task still fails. \ours{} grasps the instructed container and completes the placement. The target is specified only by combining several cues of the instruction, its color, category, and location, whose retrieval SRG sharpens while keeping every cue in the support (Sec.~\ref{sec:motivation_ca}). The base policy also loses its grasp, consistent with the failure to hold the current motion that ASG addresses by attenuating the circulation (Sec.~\ref{sec:motivation_sa}). Further examples, including failure cases, are in \cref{app:qualitative}.}
\label{sec:exp_qualitative}

\section{\rev{Analysis and Discussion}}
\label{sec:analysis}

\begin{table}[t]
\centering
\caption{\textbf{\rev{Generalization to MolmoAct2}~\cite{molmoact22026}} (SR \%, $\uparrow$).}
\label{tab:exp_cross_model}
\vspace{-0.5em}
\small
\setlength{\tabcolsep}{3pt}
\begin{tabular}{lcccc}
\toprule
& \multicolumn{2}{c}{LIBERO-Plus} & \multicolumn{2}{c}{MolmoSpaces} \\
\cmidrule(lr){2-3}\cmidrule(lr){4-5}
Method & Original & Robot & Pick & \revnew{Open} \\
\cmidrule(r){1-1}\cmidrule(lr){2-3}\cmidrule(lr){4-5}
Base policy & 97.25 & 74.10 & 37.5 & \revnew{8.5} \\
\midrule
\rowcolor{oursrow}
\textbf{\rev{\ours{}} (Ours)} & \textbf{\revnew{97.50}} & \textbf{76.44} & \textbf{\revnew{41.0}} & \textbf{\revnew{13.5}} \\
\bottomrule
\end{tabular}
\end{table}
\begin{table}[t]
\centering
\caption{\rev{\textbf{Ablation on GR00T N1.7} (LIBERO-Plus SR \%, $\uparrow$). (a) Components; ASG alone acts on all 16 blocks. (b) ASG block study with SRG applied. (c) Retrieval target of SRG alone. (d) Circulation scale of ASG in \ours{}. Bold: best per block.}}
\label{tab:exp_ablation}
\small
\setlength{\tabcolsep}{3.5pt}
\rev{
\begin{tabular}{ccccccc}
\toprule
SRG & ASG & Orig. & Lang. & Robot & Noise & Avg. \\
\midrule
\multicolumn{7}{l}{\textit{(a) Components}} \\
\ding{55} & \ding{55} & 94.2 & 84.7 & 66.4 & 86.2 & 82.9 \\
\ding{51} & \ding{55} & 94.8 & 88.9 & 68.7 & \textbf{87.1} & 84.9 \\
\ding{55} & \ding{51} & 94.5 & 86.3 & 68.5 & \textbf{87.1} & 84.1 \\
\multicolumn{2}{l}{\rev{PLADIS + Cho~\etal}} & 92.2 & 88.0 & 67.3 & 85.3 & 83.2 \\
\rowcolor{oursrow}
\ding{51} & \ding{51} & \textbf{95.5} & \textbf{89.9} & \textbf{69.2} & 87.0 & \textbf{85.4} \\
\midrule
\multicolumn{7}{l}{\textit{(b) ASG block study}} \\
\multicolumn{2}{l}{All 16} & 95.3 & 89.5 & 67.9 & 86.9 & 84.9 \\
\rowcolor{oursrow}
\multicolumn{2}{l}{Post-image 8 (Ours)} & \textbf{95.5} & \textbf{89.9} & \textbf{69.2} & \textbf{87.0} & \textbf{85.4} \\
\midrule
\multicolumn{7}{l}{\textit{(c) Retrieval target}} \\
\multicolumn{2}{l}{Sparse ($\entmax$)} & 94.5 & 86.5 & \textbf{69.7} & 85.8 & 84.1 \\
\rowcolor{oursrow}
\multicolumn{2}{l}{Sharp, $\beta_s=2$ (Ours)} & \textbf{94.8} & \textbf{88.9} & 68.7 & \textbf{87.1} & \textbf{84.9} \\
\midrule
\multicolumn{7}{l}{\textit{(d) Circulation scale}} \\
\multicolumn{2}{l}{$\kappa=1$ (SRG only)} & 94.8 & 88.9 & 68.7 & 87.1 & 84.9 \\
\multicolumn{2}{l}{$\kappa=1.2$} & 95.0 & 88.5 & \revnew{68.5} & \revnew{86.2} & \revnew{84.6} \\
\multicolumn{2}{l}{$\kappa=0.5$} & 93.8 & 87.9 & \revnew{68.6} & \revnew{\textbf{87.6}} & \revnew{84.5} \\
\multicolumn{2}{l}{$\kappa=0$} & 95.0 & 87.7 & \revnew{66.6} & \revnew{86.5} & \revnew{84.0} \\
\rowcolor{oursrow}
\multicolumn{2}{l}{Adaptive $\kappa_h$ (Ours)} & \textbf{95.5} & \textbf{89.9} & \textbf{69.2} & 87.0 & \textbf{85.4} \\
\bottomrule
\end{tabular}}
\end{table}
\begin{table}[t]
\centering
\caption{\textbf{Inference cost per action chunk on GR00T N1.7} (A6000, batch size 1, bf16). NFE: action-expert evaluations. ASG alone: all 16 self-attention blocks; \ours{}: 8 post-image blocks.}
\label{tab:exp_efficiency}
\small
\setlength{\tabcolsep}{3pt}
\rev{
\begin{tabular}{lcccc}
\toprule
Method & NFE$\downarrow$ & Latency (ms)$\downarrow$ & Overhead$\downarrow$ & GPU (ms)$\downarrow$ \\
\midrule
Base policy & 4 & 117.6 & -- & 26.5 \\
ACG~\cite{acg2025} & 8 & 234.7 & +99.5\% & 51.3 \\
SRG & 4 & 121.7 & +3.5\% & 27.3 \\
ASG & 4 & 169.0 & +43.6\% & 32.1 \\
\midrule
\rowcolor{oursrow}
\textbf{\ours{} (Ours)} & 4 & 150.6 & +28.0\% & 30.1 \\
\bottomrule
\end{tabular}}
\end{table}

\begin{figure}[t]
  \centering
  \includegraphics[width=0.97\columnwidth,trim=0 10 0 0,clip]{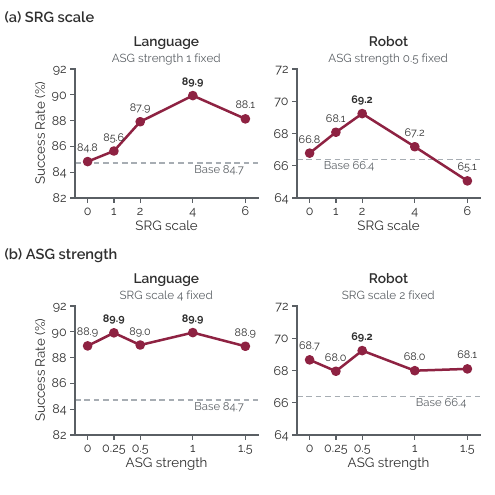}
  \vspace{-1.0em}
  \caption{\rev{\textbf{Effect of guidance strength.} SR on the Language and Robot axes versus (a) the SRG scale $\lambda$ and (b) the ASG strength $\gamma$. Dashed: base policy.}}
  \label{fig:strength} 
\end{figure}

\subsection{\rev{Effect of Each Correction}}
\label{sec:exp_ablation}
\rev{To verify that each diagnosis of Sec.~\ref{sec:motivation} translates into a gain, we ablate each correction and its Hopfield lever (Tab.~\ref{tab:exp_ablation}). Each correction alone raises the average, SRG most on Language and ASG on every axis, and combining them gives the best average. Applying the image-generation settings to both paths instead (PLADIS + Cho~\etal) reaches only 83.2\%, below either of our corrections alone, so the gain comes from the diagnoses of Sec.~\ref{sec:motivation} rather than from correcting both paths. Within SRG, sharpening outperforms sparse retrieval except on Robot (Tab.~\ref{tab:exp_ablation}(c)), consistent with Lemma~\ref{lem:sharp}. Within \ours{}, the adaptive $\kappa_h$ outperforms, on average, strengthening, constant attenuation, and removal of the circulation (Tab.~\ref{tab:exp_ablation}(d)), as diagnosed in Sec.~\ref{sec:motivation_sa}. Fig.~\ref{fig:strength} further shows that \ours{} improves the base policy over a wide range of $\lambda$ and $\gamma$, so the gains do not hinge on the selected scales.}

\subsection{\rev{Complementarity and Placement}}
\label{sec:exp_placement}
\rev{To verify the placement of Sec.~\ref{sec:method_joint}, we add ASG to SRG at all sixteen self-attention blocks or at the eight post-image blocks (Tab.~\ref{tab:exp_ablation}(b)). On the Robot axis, the all-block placement falls below either correction alone (67.9\% against 68.7\% for SRG), whereas the post-image placement exceeds both (69.2\%) and gives the best average. We attribute the drop of the all-block placement to the post-text self-attention, which directly reads the sharpened retrieval. Further placement variants are in \cref{app:placement_ablation}.}

\subsection{\rev{Inference Cost}}
\label{sec:exp_efficiency}
\rev{To examine whether the gains of \ours{} require additional policy evaluations, we measure the cost per action chunk (Tab.~\ref{tab:exp_efficiency}). \ours{} keeps the four action-expert evaluations of the base policy, whereas ACG doubles them, and increases latency by 28.0\% against 99.5\% for ACG, with unchanged peak GPU memory. Since both corrections reuse the logits of the existing forward pass, the overhead stays within the attention computation (13.6\% in GPU time; \cref{app:efficiency_detail}).}

\begin{table}[t]
\centering
\caption{\rev{\textbf{Text-to-image generation on SDXL~\cite{sdxl2024}} ($\uparrow$). Bold: best.}}
\label{tab:exp_image_extension}
\small
\setlength{\tabcolsep}{2.5pt}
\rev{
\begin{tabular}{lcccc}
\toprule
Method & CLIPScore & ImageReward & HPSv2.1 & PickScore \\
\midrule
Base sampler & 26.65 & 0.683 & 0.2684 & 22.267 \\
PLADIS~\cite{pladis2025} & \textbf{27.22} & 0.821 & 0.2662 & 22.209 \\
Cho~\etal~\cite{cho2026} & 26.52 & 0.638 & \textbf{0.2693} & 22.238 \\
\midrule
\rowcolor{oursrow}
\ours{} (Ours) & 27.21 & \textbf{0.856} & \textbf{0.2693} & \textbf{22.305} \\
\bottomrule
\end{tabular}}
\end{table}

\subsection{\rev{Extension to Text-to-Image Generation}}
\label{sec:exp_image_extension}

\rev{To examine whether the Hopfield diagnoses are specific to action generation, we apply SRG to text cross-attention and ASG to mid-block self-attention of SDXL~\cite{sdxl2024}. On 1,000 MS-COCO~\cite{coco2014} captions, \ours{} improves CLIPScore~\cite{clipscore2021}, ImageReward~\cite{imagereward2023}, HPSv2.1~\cite{hpsv2023}, and PickScore~\cite{pickscore2023} over the base sampler without retraining or additional U-Net evaluations (Tab.~\ref{tab:exp_image_extension}; samples in Fig.~\ref{fig:teaser} and \cref{app:qualitative_t2i}), so the same dual-path guidance also benefits text-to-image generation. \ours{} achieves the best ImageReward, HPSv2.1, and PickScore and is within 0.01 of PLADIS on CLIPScore, whereas PLADIS and Cho~\etal each fall below the base sampler on some metrics. The attenuation of ASG is specific to action generation: in SDXL, it changes the metrics only marginally on top of SRG (\cref{tab:app_sdxl_placement}), consistent with Cho~\etal, who instead strengthen the skew-symmetric component to escape metastable mixtures and add variation, which helps an image but not an action chunk.}

\section{Conclusion}
\label{sec:conclusion}

\rev{In this work, from a modern Hopfield analysis showing that instruction retrieval benefits from sharp but dense retrieval and that the skew-symmetric interaction should be attenuated but retained, we proposed \ours{}, a dual-path attention guidance that corrects flow-based VLA policies within a single policy evaluation. \ours{} improves GR00T N1.7 on all four LIBERO-Plus axes and on SimplerEnv, generalizes to MolmoAct2 on LIBERO-Plus and MolmoSpaces, and extends to text-to-image generation. We believe that this Hopfield view of attention offers a principled starting point for inference-time guidance across flow-based policies and generative models.}
{
    \small
    \bibliographystyle{ieeenat_fullname}
    \bibliography{main}
}

\clearpage
\maketitlesupplementary
\appendix
\counterwithin{table}{section}
\counterwithin{figure}{section}
\startcontents[appendix]
\section*{Appendix Contents}
\printcontents[appendix]{}{1}{}

\section{Experimental Details}
\label{app:exp_details}

\subsection{Models, Checkpoints, and Evaluation Sets}
\label{app:models_datasets}
For GR00T N1.7, we use its checkpoints finetuned on LIBERO~\cite{libero2023} at step 18,000,
with one checkpoint for each of the four LIBERO suites. LIBERO-Plus~\cite{liberoplus2026}
builds its perturbed instances on the 40 LIBERO tasks of LIBERO-10,
Goal, Object, and Spatial.
The evaluation contains 400 Original, 1,537 Language, 1,550 Robot,
and 1,601 Noise episodes (5,088 episodes per evaluated method).

\subsection{Evaluation Protocol and Statistical Analysis}
\label{app:protocol_stats}
For GR00T N1.7, the original sampler uses four flow steps; each
action chunk executes eight actions, with at most 720 environment
steps per episode. An episode is counted as successful once the task
condition is satisfied. Methods share the seed-0 episode schedule,
environment resets, and pinned flow noise, except Fig.~\ref{fig:ca_retrieval_analysis}(b) and \cref{tab:app_pathway}, which use seed 1. Within an evaluation axis,
we average success rates equally over the four LIBERO suites; the
LIBERO-Plus average then weights the four axes equally. All GR00T N1.7 results are obtained on an NVIDIA RTX A6000 GPU, except Fig.~\ref{fig:ca_retrieval_analysis}(b), \cref{tab:app_pathway}, and \cref{tab:app_lambda_sweep}, which are run on an RTX A5000. Since closed-loop success rates vary across GPUs, these are compared only with runs on the same GPU and with the same seed.

\noindent\revnew{\textbf{Confidence intervals.} All intervals are 95\% intervals. The error bars of Fig.~\ref{fig:ca_retrieval_analysis}(b) are closed-form Wald intervals of the paired difference in success rate between each sharpened pathway and the base policy on the same episodes, using the normal approximation ($z=1.96$) without continuity correction and without resampling. The other intervals are percentile bootstrap intervals that resample episodes with replacement: $B=2{,}000$ resamples for the cumulative attention mass of Fig.~\ref{fig:ca_retrieval_analysis}(a), and $B=5{,}000$ for Fig.~\ref{fig:sa_analysis}(b) and Fig.~\ref{fig:joint_corrections}(b). For Fig.~\ref{fig:sa_analysis}(b), the bootstrap is clustered by episode, so that all chunks of an episode are resampled together, and is run separately for each axis and outcome group (successful or failed), with Language and Robot weighted equally. For Fig.~\ref{fig:joint_corrections}(b), the bootstrap resamples the 16 analyzed episodes.}

\subsection{Guidance Implementation and Baselines}
\label{app:implementation}
SRG uses $\beta_s=2$ on the text cross-attention blocks
$\{0,4,\ldots,28\}$. \ours{} applies SRG to these blocks and ASG to the
post-image self-attention blocks $\{3,7,\ldots,31\}$. ASG alone, in the
component ablation of \cref{tab:exp_ablation}(a), is instead applied to
all 16 self-attention blocks. \ours{} adds no policy evaluation or flow
step to the original sampler.

The per-axis settings $(\lambda,\gamma)$ of \ours{} are $(1.0,0.5)$,
$(4.0,1.0)$, $(2.0,0.5)$, and $(1.5,0.5)$ for Original, Language,
Robot, and Noise, respectively. These are selected on the corresponding
evaluation axes rather than on an independent held-out split.

\noindent\textbf{Baselines.} Each baseline uses the setting recommended by its authors, shared across the four axes. PLADIS applies $\alpha$-entmax with $\alpha=1.5$ and $\lambda=2$ (Eq.~\eqref{eq:bg_pladis}) to all query rows of the eight text cross-attention blocks; \cref{tab:exp_ablation}(c) compares sparse and sharpened retrieval under the per-axis $\lambda$ of \ours{}. Cho~\etal~uses $\kappa=1.05$ and $\omega=3$ (Eq.~\eqref{eq:bg_cho}) with their adaptive schedule and output norm matching, on all 16 self-attention blocks. PLADIS + Cho~\etal~combines the two settings without further tuning. ACG uses $\lambda=2$, \ie, $(1+\lambda)\boldsymbol{v}_\theta-\lambda\boldsymbol{v}_{\mathrm{IC}}$, where $\boldsymbol{v}_{\mathrm{IC}}$ replaces the attention map of the 9th and 10th self-attention blocks with the identity, at every flow step. ASG uses $\omega=1$, \ie, the output of each post-image block is replaced by $\mathrm{At}_{\kappa_h}$.

\subsection{SimplerEnv and MolmoAct2 Protocols}
\label{app:other_bench_protocol}
SimplerEnv~\cite{simplerenv2024}, MolmoSpaces~\cite{molmospaces2026}, and LIBERO-Plus are reported as separate benchmarks rather
than pooled into a cross-benchmark success-rate average. Each VLA model
is compared with its own unguided policy under matched evaluation
conditions.

\paragraph{GR00T N1.7 on SimplerEnv.} For the WidowX setup of SimplerEnv, GR00T N1.7 uses the same guidance sites as on LIBERO-Plus (\cref{app:implementation}): SRG on the text cross-attention blocks $\{0,4,\ldots,28\}$ and ASG on the post-image self-attention blocks $\{3,7,\ldots,31\}$. Only the scales differ, with $\lambda=3$ and $\gamma=2$.

\paragraph{MolmoAct2 guidance sites.} The action expert of MolmoAct2 has 36 blocks, each with a cross-attention and a self-attention sublayer. SRG is applied to the action-token query rows of the cross-attention of all 36 blocks, restricted to the instruction and template keys, with $\beta_s=2$ and the guidance scale $\lambda$ selected per setting: $\lambda=4$ for Robot, $\lambda=1.5$ for Original, and $\lambda=1$ for both MolmoSpaces tasks. ASG is applied to the self-attention of the 18 odd blocks $\{1,3,\dots,35\}$: after RoPE, the logits of each head are split into $\mathbf{L}_{\sym}$ and $\mathbf{L}_{\skw}$, and $\mathbf{L}_{\skw}$ is scaled by $\kappa_h=\max(1-\gamma r_{\skw}^{(h)},0)$ as in Eq.~\eqref{eq:method_asc}\revnew{, with $\gamma=2$ for Robot, $\gamma=0.5$ for Original (where $\gamma=1$ gives the same success rate), $\gamma=1.5$ for the Pick task, and $\gamma=2$ for the Open task of MolmoSpaces}. The self-attention of the even blocks keeps its pretrained computation. With 10 flow steps, each action chunk applies SRG 360 times and ASG 180 times. This placement is not a direct transfer of that of GR00T N1.7: it applies ASG to half of the self-attention sublayers, and applying it to all 36 is the structural counterpart of the all-block placement of GR00T N1.7.

\paragraph{MolmoAct2 evaluation.} On LIBERO-Plus, MolmoAct2 uses its LIBERO checkpoint on the 400 Original and 1,550 Robot episodes of \cref{app:models_datasets}, executing all 10 actions of each chunk. On MolmoSpaces, it uses its DROID checkpoint, and each task is evaluated on 200 episodes taken at equal spacing from the 1,000 episodes of the official benchmark, with the official success criterion. The base policy and \ours{} share the episodes and the flow noise.

\section{Additional Attention Analyses}
\label{app:mechanistic}
\label{app:additional_analyses}
\subsection{\rev{Retrieval Distributions and Text Pathways}}
\label{app:retrieval}
\begin{table}[h]
\centering
\caption{\rev{\textbf{Sharpened versus sparse text retrieval} (LIBERO-Plus SR \%, $\uparrow$) under matched guidance settings.}}
\label{tab:app_entmax}
\small
\setlength{\tabcolsep}{3pt}
\begin{tabular}{lccccc}
\toprule
Retrieval & Orig. & Lang. & Robot & Noise & Avg. \\
\midrule
Sparse ($\alpha$-Entmax) & 94.5 & 86.5 & 69.7 & 85.8 & 84.1 \\
Sharpened (SRG) & 94.8 & 88.9 & 68.7 & 87.1 & 84.9 \\
\bottomrule
\end{tabular}
\end{table}
\begin{table}[h]
\centering
\caption{\rev{\textbf{Text-pathway combinations for SRG}} (LIBERO-Plus SR \%, $\uparrow$), run on an RTX A5000 as in Fig.~\ref{fig:ca_retrieval_analysis}(b), with seed 1. Bold: best per column.}
\label{tab:app_pathway}
\small
\setlength{\tabcolsep}{6pt}
\begin{tabular}{lcc}
\toprule
Pathways & Language & Robot \\
\midrule
Base policy & 82.9 & 65.3 \\
\midrule
Action-to-text & 83.7 & 66.9 \\
State-to-text & 83.6 & 65.8 \\
Action- and state-to-text & \textbf{86.0} & \textbf{67.8} \\
\bottomrule
\end{tabular}
\end{table}

\subsection{Symmetric-Only and Skew-Only Rollouts}
\label{app:component_isolation}
\renewcommand{\dblfloatpagefraction}{0.8}
\begin{figure*}[tp]
\centering
\includegraphics[width=0.75\textwidth]{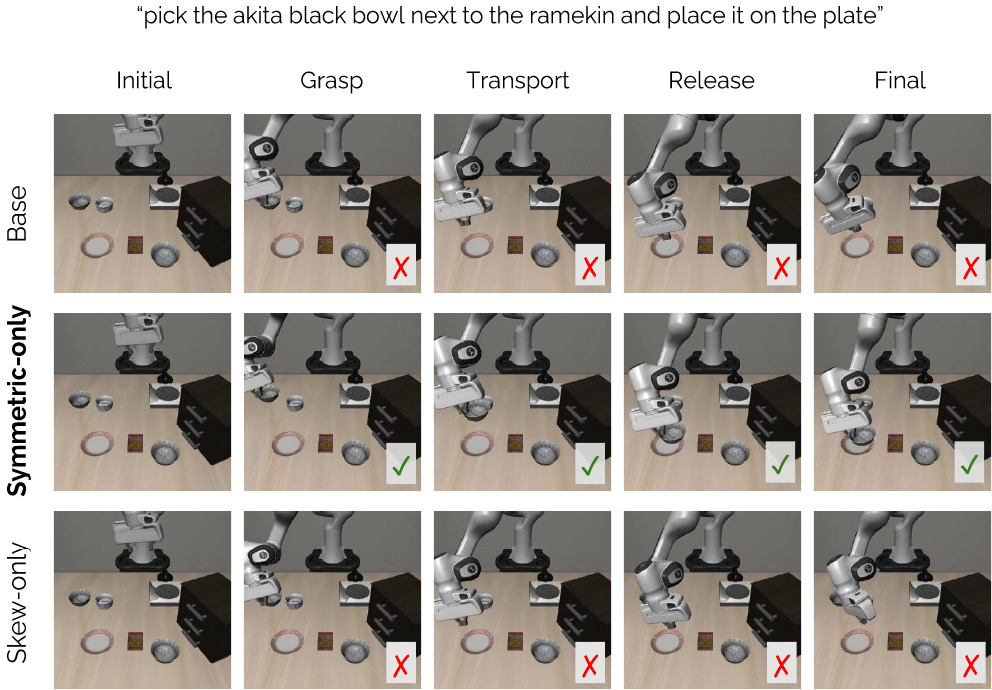}
\caption{\textbf{Episode completed only by symmetric-only attention}: rollouts of the base policy and the symmetric-only and skew-only variants of Fig.~\ref{fig:sa_analysis}(a) on the same LIBERO-Plus episode from the Robot axis. Symmetric-only attention grasps the bowl and places it on the plate, whereas the base policy and skew-only attention fail at the grasp.}
\label{fig:supp_qual_symonly}
\end{figure*}
\begin{figure*}[tp]
\centering
\includegraphics[width=0.75\textwidth]{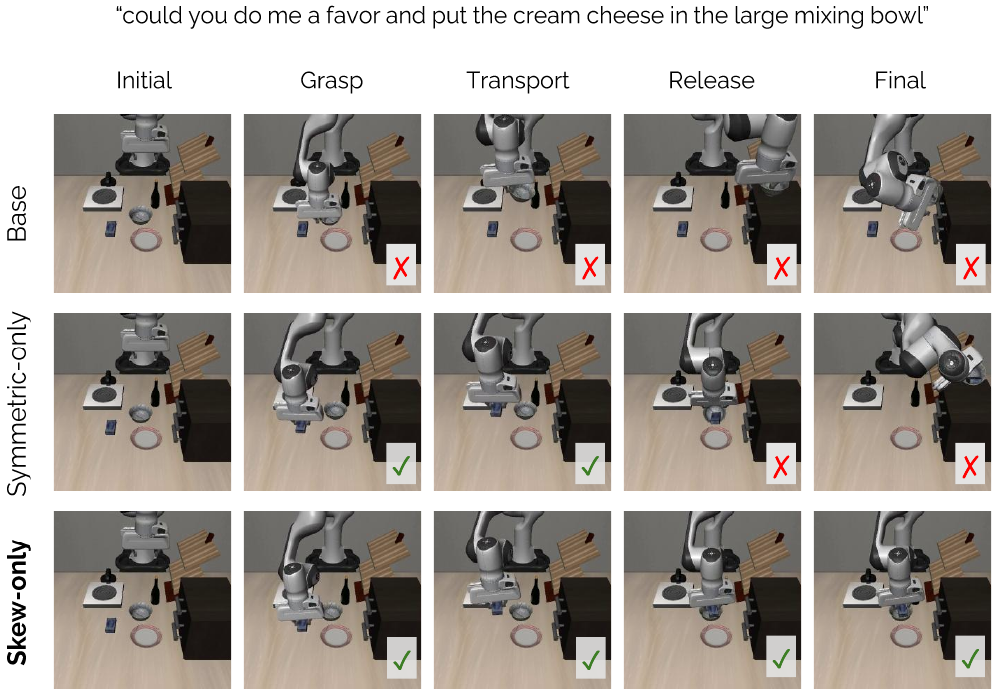}
\caption{\textbf{Episode completed only by skew-only attention}, on the same LIBERO-Plus episode from the Language axis. The base policy picks up the wrong object, and symmetric-only attention grasps the cream cheese but overturns the bowl at the release, whereas skew-only attention re-attempts the grasp and the placement until it completes the task.}
\label{fig:supp_qual_skewonly}
\end{figure*}
\begin{table}[t]
\centering
\caption{\textbf{Paired outcomes of each component-isolation variant and the base policy} on the episodes of Fig.~\ref{fig:sa_analysis}(a), in number of episodes. Sym.\ and Skew: symmetric-only and skew-only attention. Both and Neither: episodes completed by both or by neither.}
\label{tab:app_paired_base}
\small
\setlength{\tabcolsep}{3.5pt}
\begin{tabular}{lclcccc}
\toprule
Axis & Episodes & Variant & Both & \begin{tabular}[b]{@{}c@{}}Base\\only\end{tabular} & \begin{tabular}[b]{@{}c@{}}Variant\\only\end{tabular} & Neither \\
\midrule
Original & 400 & Sym. & 367 & 10 & 12 & 11 \\
 & & Skew & 354 & 23 & 14 & 9 \\
\midrule
Language & 1,537 & Sym. & 1,215 & 83 & 94 & 145 \\
 & & Skew & 1,149 & 149 & 77 & 162 \\
\midrule
Robot & 1,550 & Sym. & 882 & 143 & 142 & 383 \\
 & & Skew & 781 & 244 & 104 & 421 \\
\bottomrule
\end{tabular}
\end{table}
\begin{table}[t]
\centering
\caption{\textbf{Paired outcomes of symmetric-only and skew-only attention} on the episodes of Fig.~\ref{fig:sa_analysis}(a), in number of episodes. Both and Neither: episodes completed by both or by neither.}
\label{tab:app_paired_variants}
\small
\setlength{\tabcolsep}{3.5pt}
\begin{tabular}{lccccc}
\toprule
Axis & Episodes & Both & Sym.\ only & Skew only & Neither \\
\midrule
Original & 400 & 357 & 22 & 11 & 10 \\
Language & 1,537 & 1,137 & 172 & 89 & 139 \\
Robot & 1,550 & 754 & 270 & 131 & 395 \\
\bottomrule
\end{tabular}
\end{table}
The component-isolation analysis of Fig.~\ref{fig:sa_analysis}(a) compares the base policy with symmetric-only and skew-only self-attention, which keep only $\mathbf{L}_{\sym}$ or only $\mathbf{L}_{\skw}$ as the logits of every self-attention layer. Table~\ref{tab:app_paired_base} compares each variant with the base policy on the same episodes. Relative to the base policy, symmetric-only attention loses about as many episodes as it gains (83 against 94 on Language and 143 against 142 on Robot), whereas skew-only attention loses clearly more than it gains (149 against 77 and 244 against 104). Table~\ref{tab:app_paired_variants} compares the two variants with each other. They fail on different episodes: on Language, symmetric-only attention completes 172 episodes on which skew-only attention fails, and skew-only attention completes 89 on which symmetric-only attention fails (270 and 131 on Robot). Figs.~\ref{fig:supp_qual_symonly} and~\ref{fig:supp_qual_skewonly} show one episode of each kind. In Fig.~\ref{fig:supp_qual_symonly}, symmetric-only attention follows a stable trajectory, grasps the bowl, and places it on the plate, whereas the base policy and skew-only attention fail at the grasp. In Fig.~\ref{fig:supp_qual_skewonly}, the base policy picks up the wrong object, and symmetric-only attention grasps the cream cheese but overturns the bowl at the release. Skew-only attention does not grasp the cream cheese at first, but re-attempts the grasp and the placement in different poses and completes the task. The first episode is thus completed by holding one motion steadily and the second by switching to new attempts, in line with the roles discussed in Sec.~\ref{sec:motivation_sa}. These rollouts should be interpreted as a behavioral contrast, not as proof that either component has a unique causal function.

\subsection{Event-Aligned Attention Asymmetry}
\label{app:event_alignment}
\revnew{This section gives the procedure behind Fig.~\ref{fig:sa_analysis}(b) and the values it summarizes.}

\noindent\revnew{\textbf{Rollouts and events.} The curves use rollouts of the unguided base policy on the Language and Robot axes; recording the logits leaves the output of every forward pass unchanged. Events are detected from the executed gripper command, \ie, the sign of the gripper dimension of the environment action, where a zero keeps the previous command and the gripper starts open. After a 9-step majority filter that removes brief flickers, an open-to-close transition defines a grasp command and a close-to-open transition a release command. A transition at environment step $t$ is assigned to chunk $\lfloor t/8\rfloor$, which defines $k=0$, and transitions within one chunk count once. All events of an episode are used.}

\noindent\revnew{\textbf{Relative skew norm per chunk.} For each chunk, we take the pre-softmax self-attention logits over the 41 state and noisy-action tokens and sum $\|\mathbf{L}_{\sym}\|_F^2$ and $\|\mathbf{L}_{\skw}\|_F^2$ over the 32 heads, the four flow steps, and all 16 self-attention blocks. $r_{\skw}$ is the ratio of the summed skew energy to the total, so it is computed from the summed energies and not averaged over heads.}

\noindent\revnew{\textbf{Alignment and aggregation.} Each event contributes the window $k\in[-4,4]$. Events with fewer than four preceding chunks are discarded (163 grasp events and one release event), and positions beyond the end of an episode are left out of the average. Windows of neighboring events may overlap and are not excluded. The curves are averaged first over the events of an episode and then over episodes, separately for successful and failed episodes, with Language and Robot weighted equally. Table~\ref{tab:app_event_counts} lists the episodes and events used, and the confidence intervals follow \cref{app:protocol_stats}.}

\begin{table}[t]
\centering
\caption{\revnew{\textbf{Episodes and events in the event-aligned analysis} of Fig.~\ref{fig:sa_analysis}(b). Used: episodes with at least one retained event.}}
\label{tab:app_event_counts}
\small
\setlength{\tabcolsep}{5pt}
\revnew{%
\begin{tabular}{llcccc}
\toprule
& & \multicolumn{2}{c}{Grasp} & \multicolumn{2}{c}{Release} \\
\cmidrule(lr){3-4}\cmidrule(lr){5-6}
Axis & Outcome & Used & Events & Used & Events \\
\midrule
Language & Success & 1,191 & 1,771 & 619 & 957 \\
Language & Failure & 236 & 3,243 & 224 & 2,927 \\
Robot & Success & 919 & 1,633 & 526 & 1,040 \\
Robot & Failure & 498 & 5,076 & 481 & 4,780 \\
\bottomrule
\end{tabular}}
\end{table}

\noindent\revnew{\textbf{Size of the rise.} We define the rise as $r_{\skw}$ at $k=0$ minus its mean over $k\in\{-4,-3\}$. In successful episodes it is $0.028$ (95\% CI $[0.027,0.029]$) at grasp and $0.033$ ($[0.031,0.034]$) at release, against $0.010$ ($[0.009,0.011]$) and $0.003$ ($[0.002,0.004]$) in failed episodes. The rise in successful episodes holds on each axis: $0.029$ on Language and $0.027$ on Robot at grasp, and $0.040$ and $0.025$ at release. Averaged over all chunks of an episode, $r_{\skw}$ is $0.206$ on Language and $0.214$ on Robot in successful episodes, and $0.211$ and $0.228$ in failed ones.}

\noindent\revnew{\textbf{With ASG applied.} We repeat the analysis on rollouts of \ours{}, \ie, with SRG and ASG at the per-axis settings of \cref{app:implementation}, computing $r_{\skw}$ over the eight post-image blocks on which ASG acts. Here $r_{\skw}$ is that of the logits the policy uses, $\mathbf{L}_{\sym}+\kappa_h\mathbf{L}_{\skw}$: it is obtained from the logits recorded before the attenuation by scaling the skew energy of each head by $\kappa_h^2$ (Eq.~\eqref{eq:method_asc}). In successful episodes, the rise is $0.013$ at grasp and $0.014$ at release, against $0.027$ and $0.032$ for the base policy on the same blocks, while $r_{\skw}$ at $k=0$ falls from $0.242$ and $0.247$ to $0.161$ and $0.165$. Both changes follow from the attenuation, which is stronger where $r_{\skw}$ is higher: the circulation is lower throughout, and a rise at the commands remains at about half its size.}

\revnew{These curves are correlational: they relate the circulation to the timing of gripper commands and to the episode outcome, and do not by themselves establish a causal role.}

\subsection{Complementary SRG and ASG Corrections}
\label{app:correction_geometry}
This section gives the procedure behind Fig.~\ref{fig:joint_corrections} and the values it summarizes.

\noindent\textbf{Episodes and inputs.} The analysis uses 16 episodes of the Language axis, four from each suite. Within a suite, the episodes are grouped by the outcomes of the base policy and SRG alone (only SRG succeeds, only the base policy succeeds, both succeed, both fail), and one episode is drawn at random from each group. The rollouts follow the base policy, and at every forward pass of the action expert the same input $(\boldsymbol{z}_t,t,\boldsymbol{c})$ is also evaluated with SRG alone and with \ours{} at the Language setting ($\lambda=4$, $\gamma=1$). All inputs therefore lie on trajectories of the base policy. The 16 episodes contain 867 action chunks, \ie, 3{,}468 forward passes over the four flow steps.

\noindent\textbf{Quantities.} The output $\mathbf{y}$ is that of the last DiT block of the action expert, before the action decoder, taken over the 40 action tokens and flattened into one vector. For each forward pass, we compute $\rho$ (Eq.~\eqref{eq:method_corrections}) and the relative norms $\|\mathbf{d}_{\mathrm{SRG}}\|/\|\mathbf{y}\|$ and $\|\mathbf{d}_{\mathrm{ASG}}\|/\|\mathbf{y}\|$. They are averaged over the chunks of an episode at each flow step and then over the 16 episodes, and the overall value weights the four flow steps equally. The confidence intervals follow \cref{app:protocol_stats}.

\begin{table}[t]
\centering
\caption{\textbf{Relative correction norms per flow step} in Fig.~\ref{fig:joint_corrections}(b), with 95\% CIs.}
\label{tab:app_correction_norms}
\small
\setlength{\tabcolsep}{5pt}
\begin{tabular}{lcc}
\toprule
Flow step & $\|\mathbf{d}_{\mathrm{SRG}}\|/\|\mathbf{y}\|$ & $\|\mathbf{d}_{\mathrm{ASG}}\|/\|\mathbf{y}\|$ \\
\midrule
0 & 0.227 [0.216, 0.238] & 0.024 [0.021, 0.028] \\
1 & 0.216 [0.193, 0.241] & 0.030 [0.025, 0.035] \\
2 & 0.246 [0.212, 0.283] & 0.038 [0.032, 0.045] \\
3 & 0.333 [0.287, 0.384] & 0.055 [0.047, 0.064] \\
\midrule
All & 0.255 [0.229, 0.285] & 0.037 [0.031, 0.043] \\
\bottomrule
\end{tabular}
\end{table}

\noindent\textbf{Values.} Overall, $\rho=-0.036$ (95\% CI $[-0.061,-0.009]$), and it lies between $-0.044$ and $-0.028$ at every flow step. Table~\ref{tab:app_correction_norms} lists the relative norms of Fig.~\ref{fig:joint_corrections}(b); both are largest at the last flow step. The same measurement on the other axes, at their per-axis settings, gives $\rho=-0.026$, $-0.016$, and $0.001$ on Original, Robot, and Noise (14, 16, and 16 episodes).

\section{\rev{Proofs}}
\label{app:proofs}

\noindent\rev{\textbf{Proof of Lemma~\ref{lem:sharp}.} We work under the assumptions of~\cite[Cor.~3.1.1]{sparsehopfield2023} with $P\ge2$. Dense retrieval has $\delta=0$, and sharpened retrieval $\softmax(\beta_s\beta\boldsymbol{\Xi}^{\top}\mathbf{x})$ is dense retrieval at the inverse temperature $\beta_s\beta$. Applying~\cite[Cor.~3.1.1]{sparsehopfield2023} at $\beta_s\beta$ with $\delta=0$ gives}
\begin{equation*}
\rev{
\begin{aligned}
\Delta^{\star}(\beta_s\beta,0)&=\frac{1}{\beta_s\beta}\ln\frac{2(P-1)m}{R}+2mR\\
&=\Delta^{\star}(\beta,0)-\Big(1-\frac{1}{\beta_s}\Big)\frac{1}{\beta}\ln\frac{2(P-1)m}{R}.
\end{aligned}}
\end{equation*}
\rev{Since $R=\tfrac{1}{2}\min_{\mu\ne\nu}\|\boldsymbol{\xi}_\mu-\boldsymbol{\xi}_\nu\|\le\tfrac{1}{2}(\|\boldsymbol{\xi}_\mu\|+\|\boldsymbol{\xi}_\nu\|)\le m$ and $P\ge2$, we have $2(P-1)m/R\ge2$, so the logarithm is positive, and $\beta_s>1$ makes the subtracted term positive. At any finite inverse temperature, softmax assigns a positive weight to every unmasked pattern, so sharpened and dense retrieval have the same support, which proves Lemma~\ref{lem:sharp}.}

\noindent\rev{\textbf{Monotonicity of the attenuated skew share.} After ASG, the logits are $\mathbf{L}_{\sym}+\kappa\mathbf{L}_{\skw}$ with $\kappa=1-\gamma r$ for $r=r_{\skw}\le1/\gamma$. By the orthogonality of the two parts, their relative skew norm is}
\begin{equation*}
\rev{f(r)=\frac{\kappa^2 r}{\kappa^2 r+1-r}=\frac{g(r)}{1+g(r)},\qquad g(r)=\frac{(1-\gamma r)^2 r}{1-r}.}
\end{equation*}
\rev{Differentiating,}
\begin{equation*}
\rev{g'(r)=\frac{(1-\gamma r)\big[(1-3\gamma r)(1-r)+(1-\gamma r)\,r\big]}{(1-r)^2},}
\end{equation*}
\rev{which is positive for $r<1/(3\gamma)$, since every factor is then positive. Hence $f$ increases with $r_{\skw}$ in this range, and the ordering of the skew share across heads and over time is kept after attenuation.}

\section{\rev{Algorithm}}
\label{app:algorithm}
Algorithm~\ref{alg:duag} gives the sampling procedure of \ours{}.

\begin{algorithm}[t]
\caption{\rev{\ours{} sampling of one action chunk}}
\label{alg:duag}
\rev{\small
\begin{algorithmic}[1]
\Require Action expert $\boldsymbol{v}_\theta$, conditions $\boldsymbol{c}$, flow steps $1=t_0>\cdots>t_K=0$, scales $\beta_s,\lambda,\gamma,\omega$
\State $\boldsymbol{z}_{t_0}\sim\mathcal{N}(\mathbf{0},\mathbf{I})$
\For{$i=0,\ldots,K-1$}
  \State Evaluate $\boldsymbol{v}_\theta(\boldsymbol{z}_{t_i},t_i,\boldsymbol{c})$ once, where in each group
  \State \quad $\mathrm{CA}^{\txt}$: $\mathrm{At}\leftarrow\mathrm{At}^{\mathrm{SRG}}$ \Comment{Eq.~\eqref{eq:method_ssc}}
  \State \quad $\mathrm{SA}^{\img}$, each head $h$: $\kappa_h\leftarrow\max(1-\gamma r_{\skw}^{(h)},0)$
  \State \quad\phantom{$\mathrm{SA}^{\img}$,} $\mathrm{At}\leftarrow\mathrm{At}^{\mathrm{ASG}}$ \Comment{Eq.~\eqref{eq:method_asc}}
  \State \quad $\mathrm{SA}^{\txt}$, $\mathrm{CA}^{\img}$: unchanged
  \State $\boldsymbol{z}_{t_{i+1}}\leftarrow\boldsymbol{z}_{t_i}+(t_{i+1}-t_i)\,\boldsymbol{v}_\theta(\boldsymbol{z}_{t_i},t_i,\boldsymbol{c})$
\EndFor
\State \Return action chunk $\boldsymbol{z}_{t_K}$
\end{algorithmic}}
\end{algorithm}

\section{Additional Results and Reproducibility}
\label{app:additional_results}

\subsection{Per-Task and Multi-Seed Simulation Results}
\label{app:cross_benchmark_breakdown}
\begin{table*}[t]
\centering
\caption{\textbf{SimplerEnv WidowX results on GR00T N1.7 per task} (SR \%, $\uparrow$), averaged over three random seeds with 24 episodes per task and seed. Avg.: mean $\pm$ standard deviation over seeds. Bold: best per column.}
\label{tab:app_simplerenv}
\small
\setlength{\tabcolsep}{5pt}
\begin{tabular}{lcccccccc}
\toprule
& \multicolumn{7}{c}{Task} & \\
\cmidrule(lr){2-8}
Method & \begin{tabular}[b]{@{}c@{}}Stack\\cube\end{tabular} & \begin{tabular}[b]{@{}c@{}}Eggplant\\in basket\end{tabular} & \begin{tabular}[b]{@{}c@{}}Carrot\\on plate\end{tabular} & \begin{tabular}[b]{@{}c@{}}Spoon\\on towel\end{tabular} & \begin{tabular}[b]{@{}c@{}}Eggplant\\in sink\end{tabular} & \begin{tabular}[b]{@{}c@{}}Open\\drawer\end{tabular} & \begin{tabular}[b]{@{}c@{}}Close\\drawer\end{tabular} & Avg. \\
\midrule
Base policy & 37.5 & \textbf{62.5} & 69.4 & \textbf{93.1} & 5.6 & \textbf{100} & 97.2 & 66.47{\scriptsize$\pm$1.24} \\
PLADIS~\cite{pladis2025} & 45.8 & 37.5 & 79.2 & 87.5 & 2.8 & \textbf{100} & \textbf{98.6} & 64.48{\scriptsize$\pm$5.20} \\
Cho~\etal~\cite{cho2026} & 34.7 & 54.2 & 65.3 & 88.9 & 4.2 & \textbf{100} & 93.1 & 62.90{\scriptsize$\pm$3.49} \\
PLADIS + Cho~\etal & 47.2 & 26.4 & 72.2 & 87.5 & 5.6 & \textbf{100} & 97.2 & 62.30{\scriptsize$\pm$0.69} \\
ACG~\cite{acg2025} & \textbf{54.2} & 12.5 & \textbf{81.9} & 81.9 & 1.4 & \textbf{100} & 95.8 & 61.11{\scriptsize$\pm$0.69} \\
\midrule
\rowcolor{oursrow}
\ours{} (Ours) & 51.4 & 59.7 & 79.2 & 91.7 & \textbf{15.3} & \textbf{100} & \textbf{98.6} & \textbf{70.83}{\scriptsize$\pm$3.90} \\
\bottomrule
\end{tabular}
\end{table*}
Table~\ref{tab:app_simplerenv} breaks down the SimplerEnv WidowX results of GR00T N1.7 in Tab.~\ref{tab:exp_main} by task, averaged over three random seeds. \ours{} gives the highest average and exceeds the base policy in every seed, by 2.4, 1.8, and 8.9 pp, whereas PLADIS does so in only one seed, and Cho~\etal~and ACG fall below it in every seed. Across tasks, \ours{} improves four of the seven, most on stack cube, carrot on plate, and eggplant in sink, and is at most 2.8 pp below the base policy on the rest. ACG reaches the highest success on stack cube and carrot on plate but collapses on eggplant in basket (12.5\%), so its average falls below the base policy.

Table~\ref{tab:app_libero_suite} breaks down the LIBERO-Plus results of GR00T N1.7 in Tab.~\ref{tab:exp_main} by suite. \ours{} matches or exceeds the base policy in 13 of the 16 axis--suite pairs and improves every suite on the Language axis, by 1.7 to 8.5 pp. It is lower on the Object and Spatial suites of the Original axis, each by one episode out of 100, and on the Goal suite of the Noise axis, by 2.4 pp.

\begin{table}[t]
\centering
\caption{\textbf{LIBERO-Plus results on GR00T N1.7 per suite} (SR \%, $\uparrow$). Avg.: equal-weight mean of the four suites, as in Tab.~\ref{tab:exp_main}. Bold: best per axis and suite.}
\label{tab:app_libero_suite}
\small
\setlength{\tabcolsep}{3.5pt}
\begin{tabular}{llccccc}
\toprule
& & \multicolumn{4}{c}{LIBERO suite} & \\
\cmidrule(lr){3-6}
Axis & Method & 10 & Goal & Object & Spatial & Avg. \\
\midrule
Original & Base & 88.00 & 96.00 & \textbf{98.00} & \textbf{95.00} & 94.25 \\
\rowcolor{oursrow}
 & \ours{} & \textbf{94.00} & \textbf{97.00} & 97.00 & 94.00 & \textbf{95.50} \\
\midrule
Language & Base & 84.60 & 75.12 & 90.96 & 88.21 & 84.72 \\
\rowcolor{oursrow}
 & \ours{} & \textbf{91.64} & \textbf{83.66} & \textbf{92.66} & \textbf{91.79} & \textbf{89.94} \\
\midrule
Robot & Base & \textbf{58.52} & 63.57 & 68.59 & 74.86 & 66.39 \\
\rowcolor{oursrow}
 & \ours{} & \textbf{58.52} & \textbf{68.46} & \textbf{69.10} & \textbf{80.86} & \textbf{69.23} \\
\midrule
Noise & Base & 64.59 & \textbf{90.77} & 96.92 & 92.31 & 86.15 \\
\rowcolor{oursrow}
 & \ours{} & \textbf{67.04} & 88.39 & \textbf{97.63} & \textbf{94.87} & \textbf{86.98} \\
\bottomrule
\end{tabular}
\end{table}

\subsection{Inference Latency and Memory}
\label{app:efficiency_detail}
Table~\ref{tab:exp_efficiency} of the main paper reports the per-chunk inference cost of
GR00T N1.7 measured on an NVIDIA RTX A6000 with batch size 1, bf16
precision, and four flow steps. Latency is the wall-clock time per
action chunk (mean $\pm$ standard deviation); overhead is the latency
increase relative to the base policy; GPU time is the GPU execution
time per chunk; peak GPU memory is 5.95\,GB for every method. The base
policy, \rev{SRG}-only, \rev{ASG}-only, and \rev{\ours{}} all use the same four
action-expert velocity evaluations, so their differences arise from
attention-level computation alone, whereas ACG~\cite{acg2025} requires eight
evaluations because its guidance adds a second policy pass. Measured
values: base policy 117.6\,$\pm$\,11.9\,ms (GPU 26.5\,ms); ACG
234.7\,$\pm$\,24.1\,ms (+99.5\%, GPU 51.3\,ms); \rev{SRG}-only
121.7\,$\pm$\,6.8\,ms (+3.5\%, GPU 27.3\,ms); \rev{ASG}-only
169.0\,$\pm$\,17.6\,ms (+43.6\%, GPU 32.1\,ms); \rev{\ours{}}
150.6\,$\pm$\,14.7\,ms (+28.0\%, GPU 30.1\,ms).

\noindent\revnew{\textbf{Timing protocol.} All methods are measured in a single process on one RTX A6000 (batch size 1, bf16 weights, \texttt{torch.inference\_mode}; PyTorch 2.6.0, CUDA 12.4, cuDNN 9.1, driver 570.133, diffusers 0.35.1, transformers 4.57.3; TF32 and \texttt{torch.compile} disabled), with the same checkpoint, observation, and initial noise, re-seeding the RNG before every call; model loading is excluded. We report two latencies. The action-chunk latency of Tab.~\ref{tab:exp_efficiency} times the action head alone on precomputed VLM features over the four flow steps that produce one chunk, and the end-to-end latency of \cref{tab:app_e2e} additionally includes the VLM backbone; CPU-side observation preprocessing is excluded from both. Each method is first warmed up with 10 calls of each kind. We then run 5 rounds, rotating the order of methods in every round and reversing it in alternate rounds. In each round, every method performs 6 warm-up and 40 timed action-chunk calls and 3 warm-up and 24 timed end-to-end calls, giving 200 and 120 timed calls per method. Every call is bracketed by \texttt{torch.cuda.synchronize()}; latency is the synchronized wall-clock time (CUDA-event timings agree within 0.03\,ms), reported as mean $\pm$ standard deviation over all calls. GPU time is measured in a separate profiled run (PyTorch profiler, CUPTI) as the summed duration of all device-side activity (kernels and memory operations) during one action-chunk generation, averaged over 5 calls after 3 warm-up calls. It excludes host-side kernel-launch overhead, which accounts for most of the wall-clock latency on our host (\eg, 26.5 of the 117.6\,ms of the base policy).}

\noindent\revnew{\textbf{Attention implementation.} Attention blocks without guidance use PyTorch SDPA, with FlashAttention-2 2.7.4 in the VLM. Since both corrections are defined on the attention logits, the guided blocks use an eager implementation that forms the logits explicitly: the eight text cross-attention blocks for SRG, and the guided self-attention blocks for ASG (eight in \ours{} and all 16 for ASG alone). Within a guided block, $\mathbf{Q}\mathbf{K}^\top$ is computed once and every corrected quantity is derived from it, and the query, key, value, and output projections are those of the base policy. The reported overhead therefore includes the gap between the fused and eager attention paths; no kernel fusion is applied. For one ASG block call, the GPU time rises from 57\,$\mu$s to 146\,$\mu$s, of which about 32\,$\mu$s comes from the symmetric--skew decomposition and the adaptive scaling, and the remaining 58\,$\mu$s from the eager path itself.}

\begin{table}[t]
\centering
\caption{\revnew{\textbf{End-to-end latency per action chunk on GR00T N1.7}, including the VLM backbone (A6000, batch size 1, bf16, four flow steps; mean $\pm$ standard deviation over 120 calls). Overhead is relative to the base policy.}}
\label{tab:app_e2e}
\small
\revnew{%
\begin{tabular}{lcc}
\toprule
Method & Latency (ms)$\downarrow$ & Overhead$\downarrow$ \\
\midrule
Base policy & 185.3\,$\pm$\,20.7 & -- \\
ACG~\cite{acg2025} & 289.6\,$\pm$\,18.8 & +56.3\% \\
SRG & 187.6\,$\pm$\,14.9 & +1.3\% \\
ASG & 229.3\,$\pm$\,18.0 & +23.8\% \\
\midrule
\rowcolor{oursrow}
\ours{} (Ours) & 209.1\,$\pm$\,12.4 & +12.9\% \\
\bottomrule
\end{tabular}}
\end{table}

\revnew{\cref{tab:app_e2e} reports the end-to-end latency. The VLM forward takes 60--64\,ms and is identical across methods, since no method modifies the backbone; the relative overhead of \ours{} therefore drops from 28.0\% for the action head to 12.9\% end to end, against 56.3\% for ACG.}

\subsection{Image-Generation Evaluation Protocol}
\label{app:image_generation}
The image-generation extension (\cref{tab:exp_image_extension}) uses SDXL Base 1.0~\cite{sdxl2024} in fp16 without the refiner, with the Euler discrete scheduler, 25 steps, a CFG scale of 5 without a negative prompt, and a resolution of $1024\times1024$. Prompts are 1,000 MS-COCO~\cite{coco2014} 2014 validation captions, one per image; each prompt has a fixed seed, and all methods share the initial latent. The guidance settings are selected on the same 1,000 captions rather than on a separate held-out set. SRG uses $\beta_s=2$ and $\lambda=2$ on all 70 text cross-attention layers of the U-Net, on the conditional branch of CFG at every step. In \ours{}, ASG uses $\gamma=1$ on the ten self-attention layers of the mid block and computes $\kappa_h$ per head on both CFG branches. PLADIS~\cite{pladis2025} uses $\alpha$-entmax with $\alpha=1.5$ and $\lambda=2$ on all 70 text cross-attention layers, on both CFG branches. Cho~\etal~\cite{cho2026} uses $\kappa=1.2$ and $\omega=5$ in their adaptive setting with output norm matching, on all 70 self-attention layers and both CFG branches. CLIPScore~\cite{clipscore2021} uses CLIP ViT-L/14, ImageReward~\cite{imagereward2023} uses ImageReward-v1.0, HPSv2.1 uses the ViT-H-14 model of HPSv2~\cite{hpsv2023}, and PickScore~\cite{pickscore2023} uses PickScore-v1 (CLIP ViT-H/14). Fig.~\ref{fig:supp_qual_sdxl} shows additional samples, complementing the right panel of Fig.~\ref{fig:teaser}.

Table~\ref{tab:app_sdxl_placement} varies the self-attention layers that receive ASG on top of SRG. With ASG on all 70 layers, ImageReward and HPSv2.1 fall below SRG alone, whereas the mid-block placement of \ours{} keeps every metric within 0.004 of SRG alone, so the marginal change noted in \cref{sec:exp_image_extension} of the main paper refers to this placement.

\begin{table}[t]
\centering
\caption{\textbf{ASG placement on SDXL} (1,000 MS-COCO captions). SRG ($\lambda=2$, $\beta_s=2$) is applied in every row; rows differ in the self-attention layers that receive ASG. Bold: best per column.}
\label{tab:app_sdxl_placement}
\small
\setlength{\tabcolsep}{3pt}
\begin{tabular}{lcccc}
\toprule
ASG layers & $\gamma$ & CLIPScore$\uparrow$ & ImageReward$\uparrow$ & HPSv2.1$\uparrow$ \\
\midrule
\revnew{None (SRG)} & -- & \textbf{27.21} & 0.852 & \textbf{0.2694} \\
All 70 & 1 & 27.20 & 0.816 & 0.2672 \\
\midrule
\rowcolor{oursrow}
\revnew{Mid 10 (Ours)} & 1 & \textbf{27.21} & \textbf{0.856} & 0.2693 \\
\bottomrule
\end{tabular}
\end{table}

\section{Ablations and Sensitivity Analysis}
\label{app:additional_ablations}

\subsection{Guidance-Strength Selection}
\label{app:hyperparameter_sweep}
Table~\ref{tab:app_lambda_sweep} reports the sweep from which the per-axis SRG scales of \cref{app:implementation} are taken. Every run applies SRG alone ($\beta_s=2$, without ASG) and differs only in $\lambda$; for each axis, we select the $\lambda$ with the highest success rate. The sweep is run on an RTX A5000, so its values are compared with the base policy on the same GPU rather than with the A6000 results of the main paper (\cref{app:protocol_stats}). Fig.~\ref{fig:strength} of the main paper shows the sweeps of \ours{} on Language and Robot.

\begin{table}[t]
\centering
\caption{\textbf{SRG scale sweep on GR00T N1.7} (LIBERO-Plus SR \%, $\uparrow$; SRG alone, RTX A5000). Base: base policy on the same GPU. Bold: selected $\lambda$ of each axis; --: not run.}
\label{tab:app_lambda_sweep}
\small
\setlength{\tabcolsep}{6pt}
\begin{tabular}{ccccc}
\toprule
$\lambda$ & Orig. & Lang. & Robot & Noise \\
\midrule
Base & 94.25 & 85.64 & 67.07 & 85.86 \\
\midrule
1.0 & \textbf{95.25} & 86.19 & 67.12 & 87.02 \\
1.5 & 94.00 & 86.16 & 67.45 & \textbf{87.45} \\
2.0 & 93.00 & 88.14 & \textbf{68.66} & 85.83 \\
2.5 & 93.50 & 88.14 & 68.41 & 86.08 \\
3.0 & 92.75 & 88.76 & 67.63 & -- \\
4.0 & -- & \textbf{89.14} & 68.33 & -- \\
5.0 & -- & 88.55 & -- & -- \\
6.0 & -- & 88.48 & -- & -- \\
\bottomrule
\end{tabular}
\end{table}

Table~\ref{tab:app_gamma_sweep} reports the ASG strength, on the A6000 as in the main paper. (a) With SRG at the selected $\lambda$ of each axis and ASG on the post-image blocks, we select the $\gamma>0$ with the highest success rate among the candidates that were run, which differ across axes; $\gamma=0$ is SRG alone. On Noise, no candidate exceeds SRG alone, and the selected $\gamma$ stays within 0.2 pp of it. (b) For ASG alone on all 16 self-attention blocks, the ASG-alone row of \cref{tab:exp_ablation}(a) in the main paper takes the best $\gamma$ of each axis.

\begin{table}[t]
\centering
\caption{\textbf{ASG strength sweep on GR00T N1.7} (LIBERO-Plus SR \%, $\uparrow$; RTX A6000). (a) SRG at the selected $\lambda$ of each axis (1.0, 4.0, 2.0, and 1.5); $\gamma=0$ is SRG alone. (b) ASG without SRG. Bold: selected $\gamma$ of each axis; --: not run.}
\label{tab:app_gamma_sweep}
\small
\setlength{\tabcolsep}{5pt}
\begin{tabular}{ccccc}
\toprule
$\gamma$ & Orig. & Lang. & Robot & Noise \\
\midrule
\multicolumn{5}{l}{\textit{(a) \ours{} (ASG on post-image blocks)}} \\
0 (SRG only) & 94.75 & 88.91 & 68.66 & 87.11 \\
0.25 & -- & 89.92 & 67.95 & 86.12 \\
0.5 & \textbf{95.50} & 88.97 & \textbf{69.23} & \textbf{86.98} \\
1.0 & 94.25 & \textbf{89.94} & 67.99 & 86.75 \\
1.5 & -- & 88.88 & 68.10 & -- \\
2.0 & -- & 87.26 & -- & -- \\
\midrule
\multicolumn{5}{l}{\textit{(b) ASG alone (all 16 blocks)}} \\
1.0 & 93.50 & 83.97 & 66.88 & \textbf{87.11} \\
1.5 & 93.75 & 85.66 & \textbf{68.45} & 86.69 \\
2.0 & \textbf{94.50} & \textbf{86.31} & 66.53 & 86.83 \\
\bottomrule
\end{tabular}
\end{table}

\subsection{Self-Attention Placement and Block Selection}
\label{app:placement_ablation}
Table~\ref{tab:app_placement} expands the placement rows of \cref{tab:exp_ablation}(b) in
the main paper. Every row applies \rev{SRG} to all eight text cross-attention blocks with the
axis-wise selected guidance strengths; rows differ only in which
self-attention blocks receive \rev{ASG}. Compared with SRG-only, applying ASG to all 16 self-attention blocks raises Original and Language but lowers Robot and Noise, whereas confining it to the eight post-image blocks improves Original, Language, and Robot and stays within 0.2 pp on Noise. Confining ASG to the eight post-text blocks $\{1,5,\ldots,29\}$ gives the highest Language and ties for the highest Original but the lowest Robot, 1.7 pp below SRG-only, consistent with the attribution of the all-block drop to the post-text self-attention in \cref{sec:exp_placement} of the main paper. The odd-group and even-group placements apply ASG to both self-attention blocks of every other group of four blocks, \ie, to blocks $\{1,3,9,11,\ldots\}$ or $\{5,7,13,15,\ldots\}$. These two and the block-selective placement on $\{19,21,\ldots,27\}$ all fall below the post-image placement on Language, Robot, and Noise. The post-image placement attains the highest Robot and the highest average.

\begin{table}[t]
\centering
\caption{\textbf{\rev{ASG} placement on GR00T N1.7} (LIBERO-Plus SR \%, $\uparrow$). \rev{SRG} is applied in every row; rows differ in the self-attention (SA) blocks that receive \rev{ASG}. Bold: best per column.}
\label{tab:app_placement}
\small
\setlength{\tabcolsep}{3pt}
\begin{tabular}{lccccc}
\toprule
\rev{ASG} placement & Orig. & Lang. & Robot & Noise & Avg. \\
\midrule
None (\rev{SRG}-only) & 94.8 & 88.9 & 68.7 & \textbf{87.1} & 84.9 \\
All SA & 95.3 & 89.5 & 67.9 & 86.9 & 84.9 \\
Post-text SA & \textbf{95.8} & \textbf{90.0} & 67.0 & 86.7 & 84.9 \\
Odd-group SA & \textbf{95.8} & 89.3 & 68.3 & 86.2 & 84.9 \\
Even-group SA & 93.3 & 89.3 & 67.4 & 86.1 & 84.0 \\
Block-selective SA & 94.5 & 87.7 & 67.3 & 86.3 & 83.9 \\
\midrule
\rowcolor{oursrow}
Post-image SA (Ours) & 95.5 & 89.9 & \textbf{69.2} & 87.0 & \textbf{85.4} \\
\bottomrule
\end{tabular}
\end{table}

\subsection{Component and Matched-Setting Controls}
\label{app:matched_controls}
Table~\ref{tab:app_matched_controls} adds two controls, run on the A6000 with the episodes of the main paper. (a) ASG alone on the eight post-image blocks, with the $\gamma$ of \ours{}, stays near the base policy, whereas adding it to SRG improves Original, Language, and Robot (\cref{tab:app_gamma_sweep}(a)); at this placement, ASG contributes through its combination with SRG. (b) The scales of \ours{} are selected per axis, whereas each baseline uses one recommended setting (\cref{app:implementation}). We therefore also select the baselines per axis on the same episodes: PLADIS takes the better of its recommended $\lambda=2$ and the $\lambda$ of \ours{}, and Cho~\etal~the best of up to 24 settings of $(\kappa,\omega)$ and its schedule. Both remain below \ours{} on average, although Cho~\etal~is higher on Original and Noise and PLADIS on Robot. On every axis, the best setting of Cho~\etal~has $\kappa<1$, \ie, it attenuates rather than strengthens the circulation, consistent with \cref{sec:motivation_sa} of the main paper.

\begin{table}[t]
\centering
\caption{\textbf{Matched-setting controls on GR00T N1.7} (LIBERO-Plus SR \%, $\uparrow$; RTX A6000). (a) ASG without SRG, at the placement and $\gamma$ of \ours{}. (b) Baselines with the setting selected per axis. Bold: best per column.}
\label{tab:app_matched_controls}
\small
\setlength{\tabcolsep}{3pt}
\begin{tabular}{lccccc}
\toprule
Method & Orig. & Lang. & Robot & Noise & Avg. \\
\midrule
Base policy & 94.25 & 84.72 & 66.39 & 86.15 & 82.88 \\
\midrule
\multicolumn{6}{l}{\textit{(a) Component at the placement of \ours{}}} \\
ASG alone & 93.75 & 84.82 & 66.78 & 85.30 & 82.66 \\
\midrule
\multicolumn{6}{l}{\textit{(b) Baselines selected per axis}} \\
PLADIS~\cite{pladis2025} & 94.50 & 88.23 & \textbf{69.73} & 85.86 & 84.58 \\
Cho~\etal~\cite{cho2026} & \textbf{96.00} & 85.71 & 67.87 & \textbf{87.18} & 84.19 \\
\midrule
\rowcolor{oursrow}
\ours{} (Ours) & 95.50 & \textbf{89.94} & 69.23 & 86.98 & \textbf{85.41} \\
\bottomrule
\end{tabular}
\end{table}

\section{Scope and Limitations}
\label{app:scope}

\subsection{Applicable VLA Architectures}
\label{app:architecture_scope}
The method targets pretrained action experts with identifiable text
cross-attention and square self-attention operations. In GR00T N1.7~\cite{gr00tn172026}, the 32-layer action expert repeats
the text CA, post-text SA, image CA, and post-image SA sequence
eight times. \ours{} modifies all eight
text CA blocks and only the eight post-image SA blocks. Transferring
the method to another architecture requires identifying the corresponding
conditioning and action-interaction pathways, rather than copying
GR00T-specific block indices.

\section{Qualitative Results}
\label{app:qualitative}
\subsection{Robot Manipulation}
\label{app:qualitative_robot}

\begin{figure*}[tp]
\centering
\includegraphics[width=0.75\textwidth]{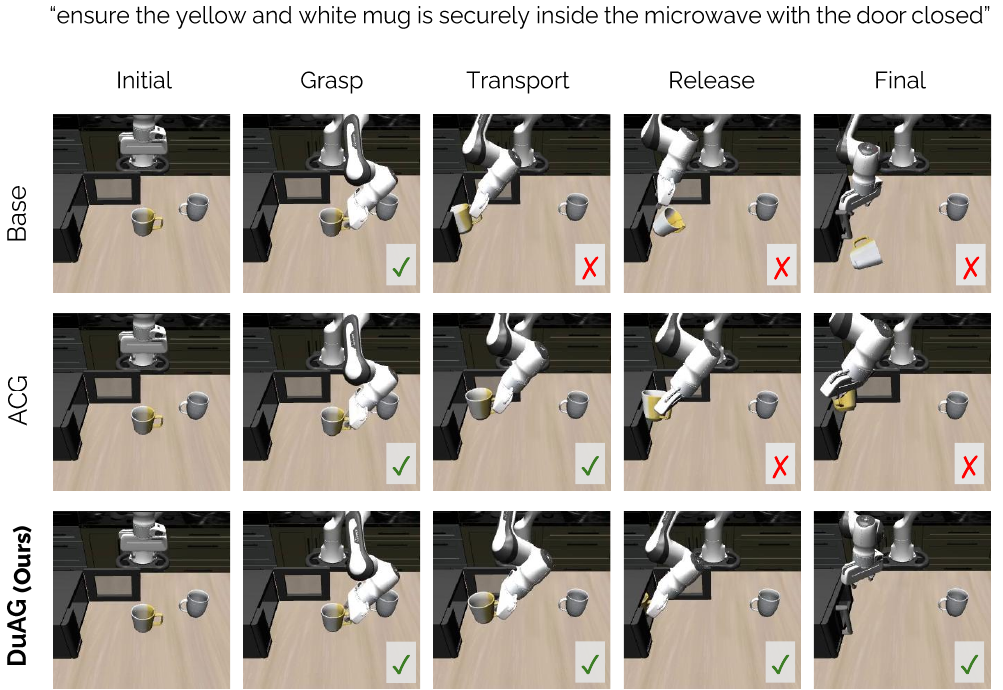}
\caption{\textbf{LIBERO-Plus rollout on the Language axis} of the base policy, ACG, and \ours{} on the same episode. All three grasp the mug, but the base policy drops it during transport and ACG fails to release it inside the microwave, whereas \ours{} completes every stage through the final placement.}
\label{fig:supp_qual_mug}
\end{figure*}

\begin{figure*}[tp]
\centering
\includegraphics[width=0.75\textwidth]{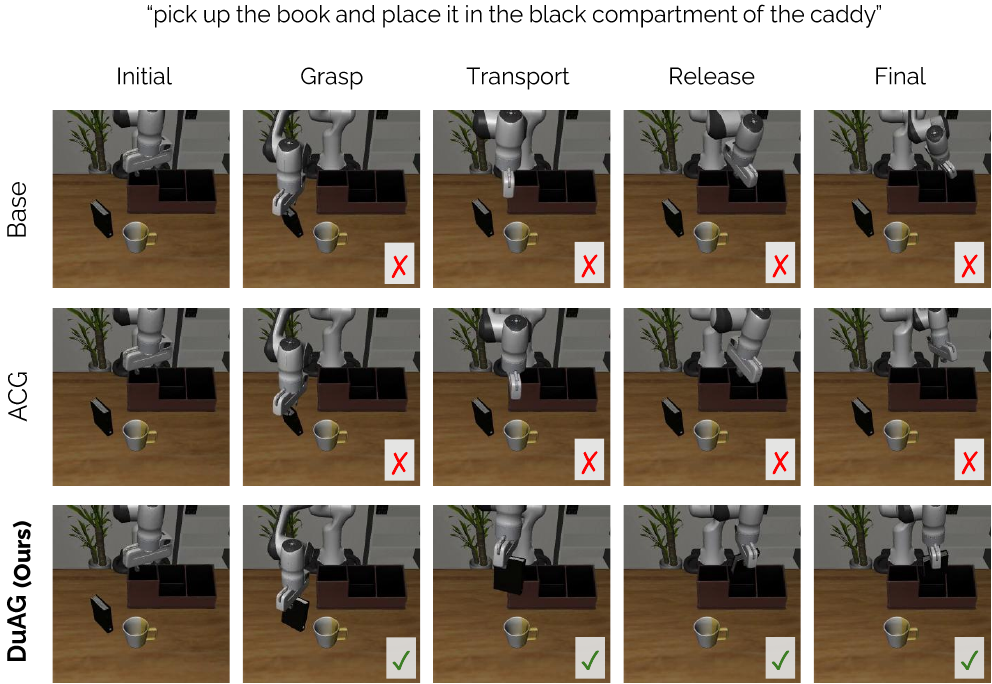}
\caption{\textbf{LIBERO-Plus rollout on the Robot axis} of the base policy, ACG, and \ours{} on the same episode. The base policy and ACG fail at the grasp, whereas \ours{} grasps the book and places it in the caddy.}
\label{fig:supp_qual_robot}
\end{figure*}

\begin{figure*}[tp]
\centering
\includegraphics[width=0.75\textwidth]{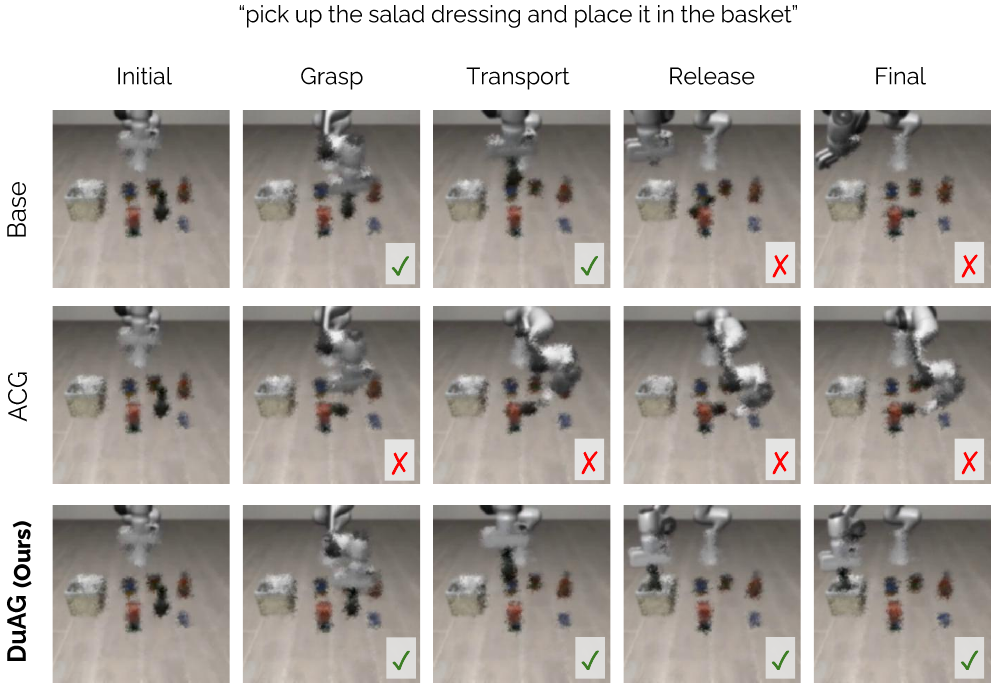}
\caption{\textbf{LIBERO-Plus rollout on the Noise axis} of the base policy, ACG, and \ours{} on the same episode. The base policy grasps and transports the salad dressing but fails at the release, and ACG fails at the grasp, whereas \ours{} completes every stage.}
\label{fig:supp_qual_noise}
\end{figure*}

\begin{figure*}[tp]
\centering
\includegraphics[width=0.75\textwidth]{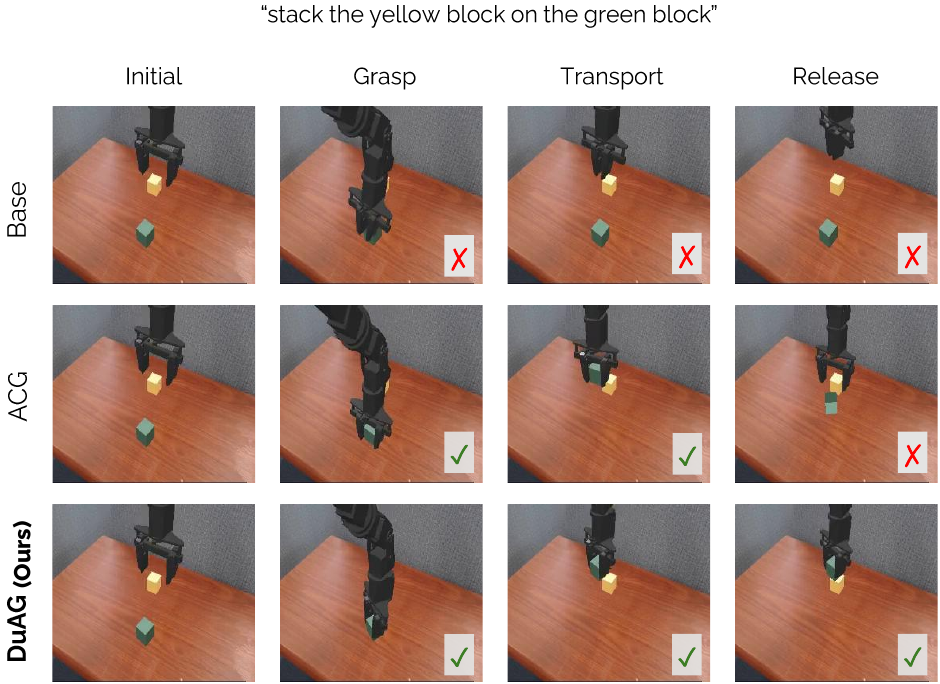}
\caption{\textbf{SimplerEnv WidowX rollout} of the base policy, ACG, and \ours{} on the same episode of the stack-cube task. The base policy fails at the grasp, and ACG grasps and transports the block but fails at the release, whereas \ours{} stacks it on the other block.}
\label{fig:supp_qual_simpler_stack}
\end{figure*}

\begin{figure*}[tp]
\centering
\includegraphics[width=0.75\textwidth]{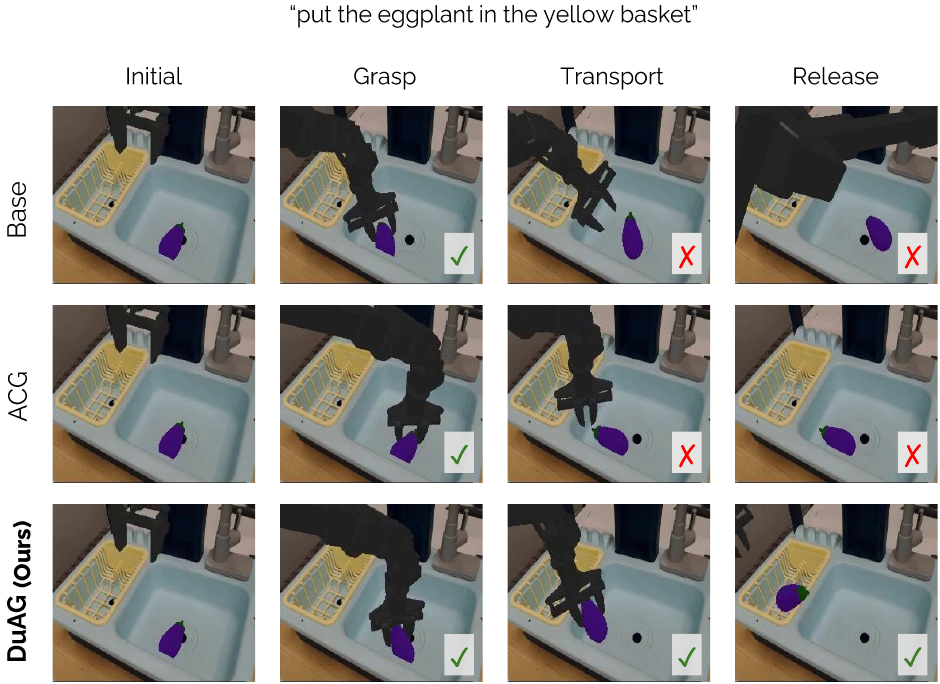}
\caption{\textbf{SimplerEnv WidowX rollout} of the base policy, ACG, and \ours{} on the same episode of the eggplant-in-basket task. The base policy and ACG grasp the eggplant but fail at the transport, whereas \ours{} places it in the basket.}
\label{fig:supp_qual_simpler}
\end{figure*}

\begin{figure*}[tp]
\centering
\includegraphics[width=\textwidth]{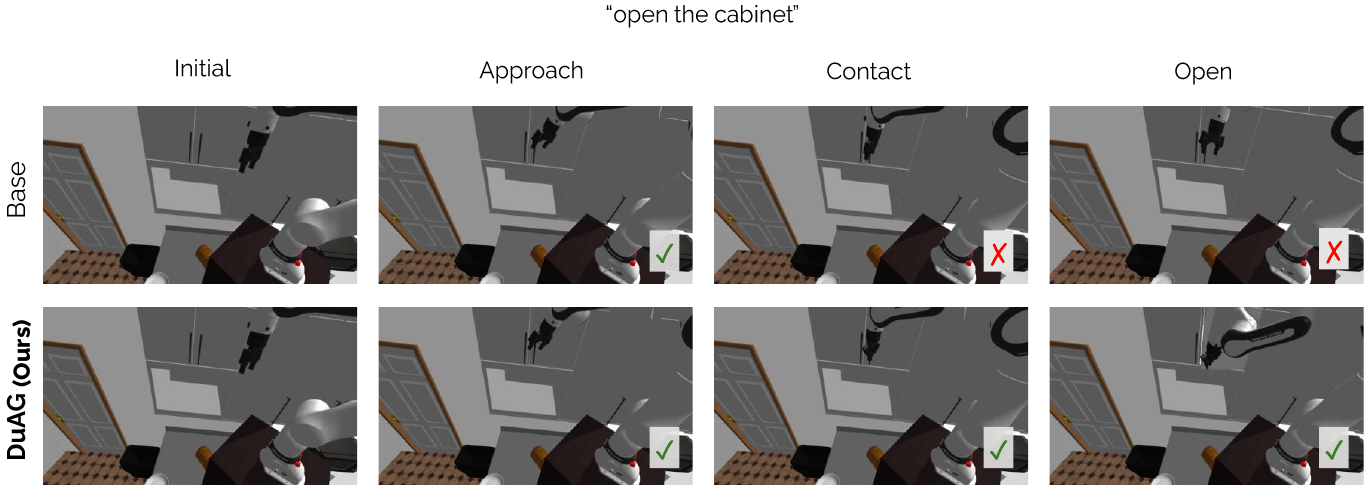}
\caption{\textbf{MolmoAct2 rollout on the Open task of MolmoSpaces} for the base policy and \ours{} on the same episode. The base policy approaches the cabinet but fails at the contact stage, whereas \ours{} completes every stage and opens the cabinet.}
\label{fig:supp_qual_molmo_open}
\end{figure*}

\begin{figure*}[tp]
\centering
\includegraphics[width=\textwidth]{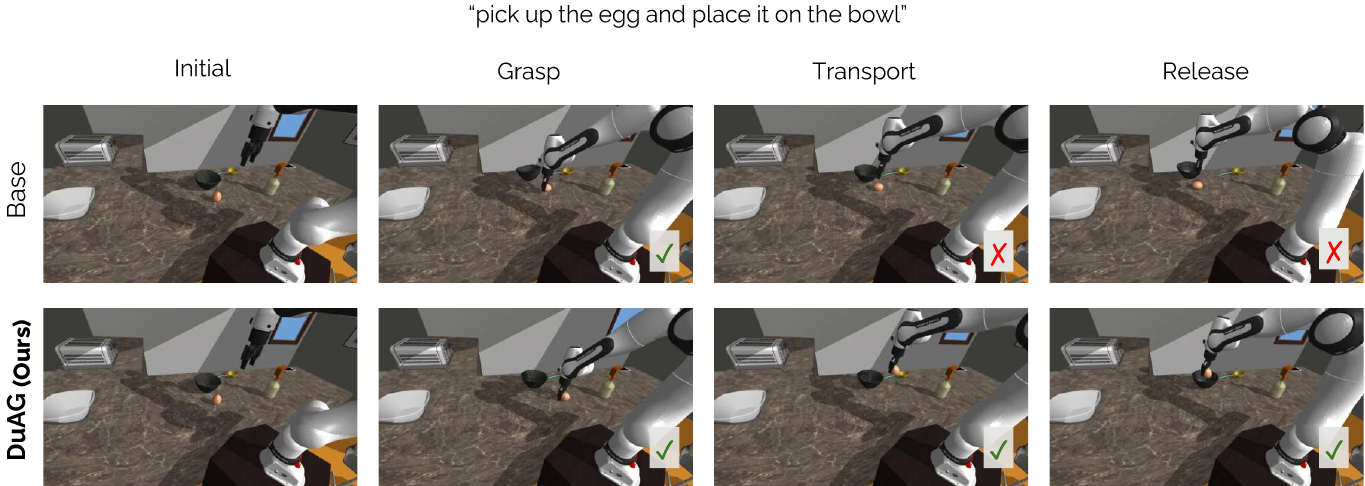}
\caption{\textbf{MolmoAct2 rollout on the Pick \& Place task of MolmoSpaces} for the base policy and \ours{} on the same episode. The base policy drops the egg during transport, whereas \ours{} places it on the bowl.}
\label{fig:supp_qual_molmo}
\end{figure*}

Fig.~\ref{fig:supp_qual_mug} shows another paired rollout on LIBERO-Plus, in which the failures occur after the grasp rather than in selecting the object as in Fig.~\ref{fig:teaser}. Figs.~\ref{fig:supp_qual_robot} and~\ref{fig:supp_qual_noise} show paired rollouts on the Robot and Noise axes, and Figs.~\ref{fig:supp_qual_simpler_stack} and~\ref{fig:supp_qual_simpler} on the stack-cube and eggplant-in-basket tasks of SimplerEnv WidowX; in each, \ours{} completes an episode on which the base policy and ACG fail. Fig.~\ref{fig:supp_qual_molmo_open} shows a paired rollout of MolmoAct2 on the Open task of MolmoSpaces evaluated in Tab.~\ref{tab:exp_cross_model}, and Fig.~\ref{fig:supp_qual_molmo} shows one on the Pick \& Place task, a qualitative example beyond the Pick and Open tasks of that table.

\subsection{Text-to-Image Generation}
\label{app:qualitative_t2i}
\begin{figure*}[tp]
\centering
\includegraphics[width=0.75\textwidth]{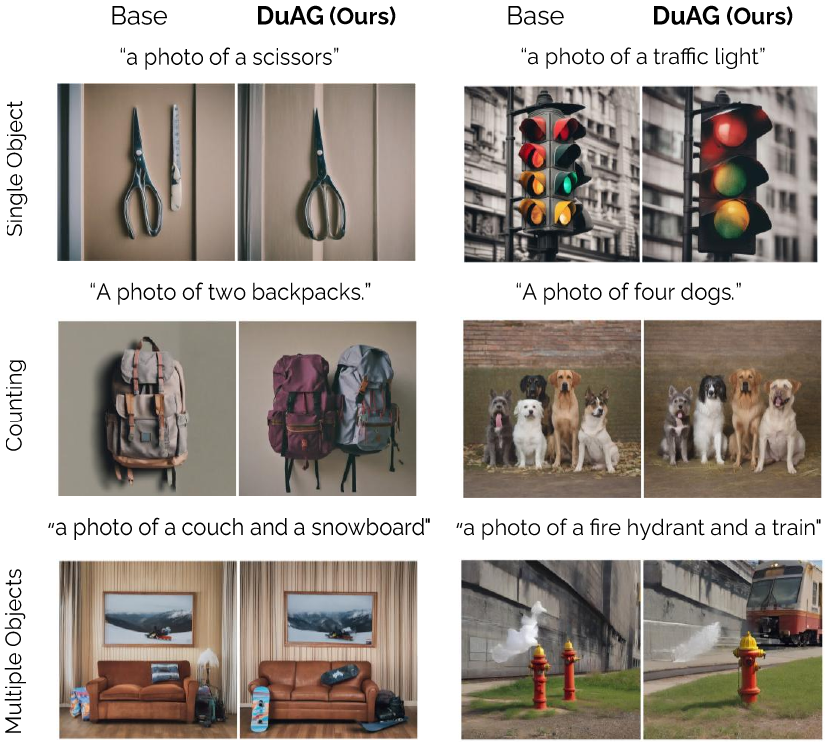}
\caption{\textbf{Additional SDXL samples} without and with \ours{}, grouped by prompt type. \ours{} removes an unprompted object (scissors), matches the requested count (two backpacks, four dogs), and generates both requested objects (fire hydrant and train).}
\label{fig:supp_qual_sdxl}
\end{figure*}

Fig.~\ref{fig:supp_qual_sdxl} shows additional SDXL samples for the prompts of Tab.~\ref{tab:exp_image_extension}, grouped by prompt type.

\subsection{Failure Cases}
\label{app:qualitative_failure}
\begin{figure*}[tp]
\centering
\includegraphics[width=0.75\textwidth]{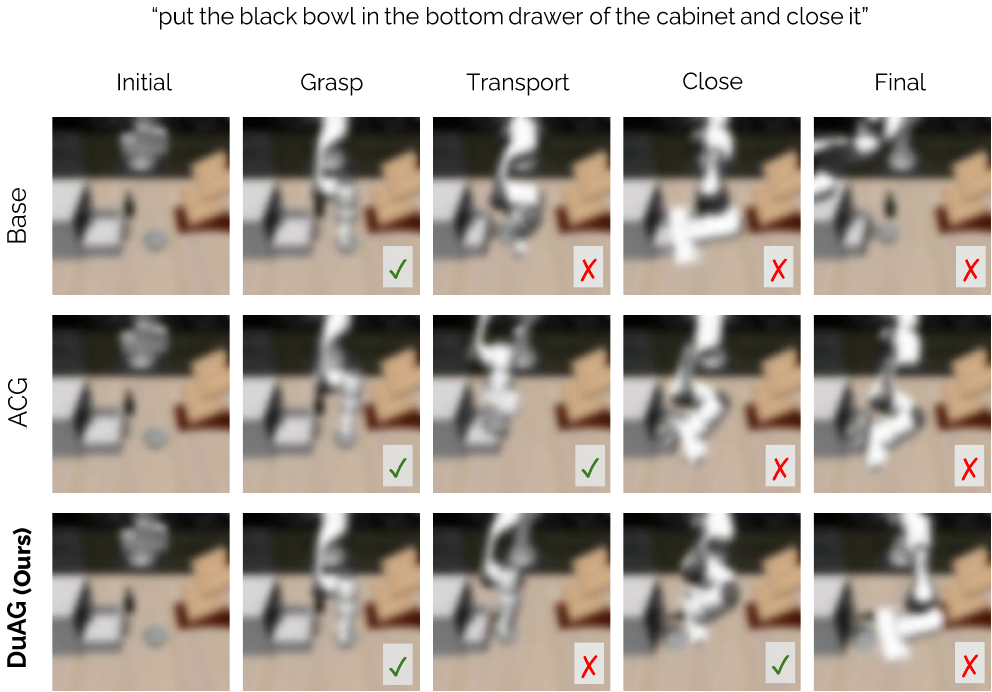}
\caption{\textbf{Failure case on LIBERO-Plus} for the base policy, ACG, and \ours{} on the same episode from the Noise axis. All three grasp the bowl, but none completes the task: the base policy fails at both the transport and close stages, ACG transports the bowl but does not close the drawer, and \ours{} closes the drawer but fails to transport the bowl.}
\label{fig:supp_qual_failure}
\end{figure*}

\begin{figure*}[tp]
\centering
\includegraphics[width=\textwidth]{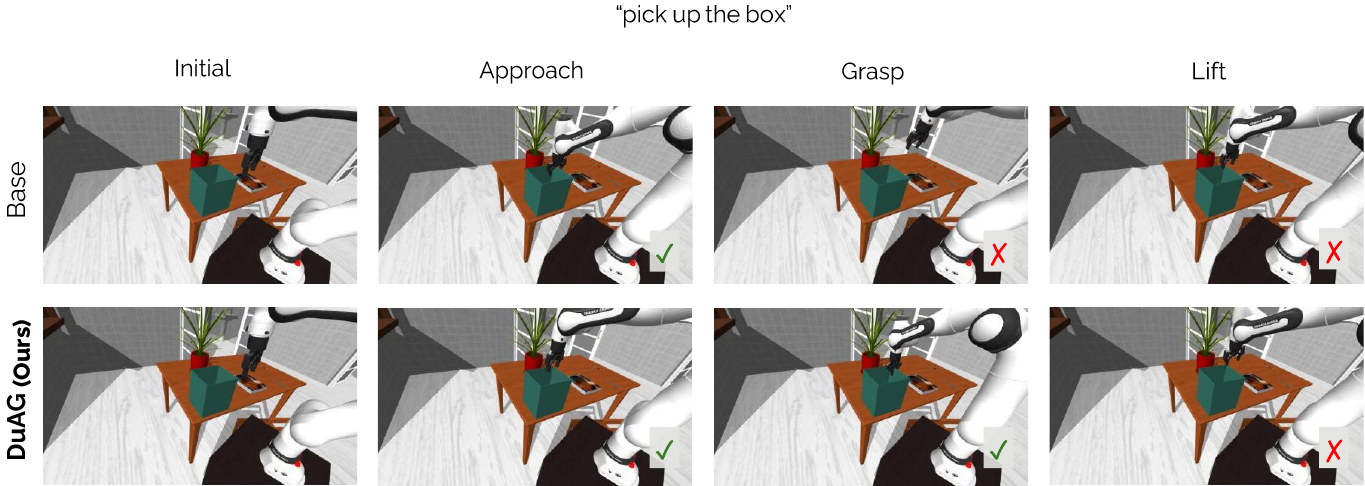}
\caption{\textbf{MolmoAct2 failure case on the Pick task of MolmoSpaces} for the base policy and \ours{} on the same episode. Both approach the box, but neither completes the task: the base policy fails at the grasp stage, and \ours{} grasps the box but fails to lift it.}
\label{fig:supp_qual_molmo_failure}
\end{figure*}

Fig.~\ref{fig:supp_qual_failure} shows an episode from the Noise axis of LIBERO-Plus on which the base policy, ACG, and \ours{} all fail. Each method completes the grasp, but none completes both the transport and close stages. Fig.~\ref{fig:supp_qual_molmo_failure} shows an episode of the Pick task of MolmoSpaces on which both the base policy and \ours{} fail with MolmoAct2. \ours{} completes the grasp stage, at which the base policy fails, but does not lift the box.

\renewcommand{\dblfloatpagefraction}{0.8}

\end{document}